\pdfoutput=1
\documentclass[letterpaper]{article} 
\usepackage{aaai2027}
\usepackage[hyphens]{url}  
\usepackage{graphicx} 
\usepackage{natbib}  
\usepackage{caption} 
\usepackage{multirow}
\usepackage{amsmath}
\usepackage{amssymb}
\usepackage{booktabs}

\usepackage{cleveref}
\usepackage{pdfpages}
\author{%
Yibo Zhang\textsuperscript{\rm 1,2}\equalcontrib,
Boyang Sheng\textsuperscript{\rm 1}\equalcontrib,
Tianyu Dong\textsuperscript{\rm 1},
Bingyu Cao\textsuperscript{\rm 1},
Zhanyin Gao\textsuperscript{\rm 1},\\
Ye Wang\textsuperscript{\rm 1},
Yilin Wang\textsuperscript{\rm 3},
Tieru Wu\textsuperscript{\rm 1},
Rui Ma\textsuperscript{\rm 1}\corresponding}
\affiliations{%
\textsuperscript{\rm 1}Jilin University\\
\textsuperscript{\rm 2}Shanghai Innovation Institute\\
\textsuperscript{\rm 3}Adobe}
\begin{document}

\title{StyleMV: Towards High-Quality Stylized Multi-View Image Generation} 

\maketitle

\begin{abstract}
Stylized multi-view image generation supports digital content creation, yet its development is constrained by the lack of large-scale, high-quality stylized multi-view training data. Existing multi-view generation methods mainly rely on real images or renderings of 3D assets with limited artistic diversity, restricting their stylistic expressiveness.
Our key insight is that multi-view data and multimodal generative models offer complementary sources of knowledge: the former provide consistent content and viewpoint structure, while the latter contribute broad artistic priors.
To turn this complementarity into reliable training supervision, we propose StyleMV-Filter, which detects structural misalignment and content leakage through multimodal reasoning and viewpoint irregularity through a dedicated scorer.
Using this pipeline, we construct StyleMV-300K, a large-scale synthetic dataset with over 303K high-quality stylized multi-view images covering 85 fine-grained style categories and 5,114 objects.
We further propose StyleMV, a unified framework supporting both text-guided and image-text-guided generation, with a perceptual supervision signal derived from corresponding raw multi-view images. We also establish StyleMV-Bench, a unified benchmark that evaluates both tasks under matched content and style coverage spanning diverse object categories and artistic styles. Extensive experiments show that StyleMV generates high-quality, consistent multi-view images with rich stylistic expression.
\end{abstract}

\begin{figure*}[t]
    \centering
    \includegraphics[width=1\textwidth]{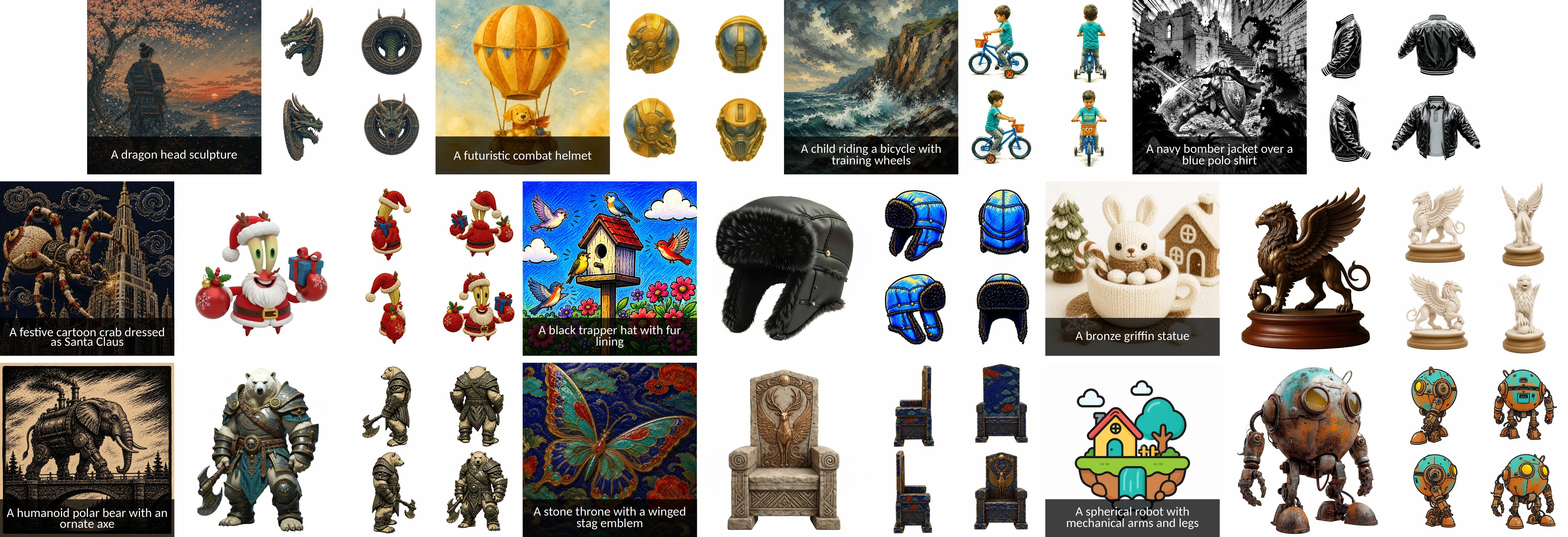}
    \caption{Unified stylized multi-view generation with StyleMV. Across diverse content and artistic appearances, StyleMV supports both text-guided (top) and image-text-guided (bottom) generation, delivering high-quality stylized multi-view images with rich style expression. Each group shows the style reference, the optional content reference, and the generated result.}
    \label{fig:ood}
\end{figure*}

\section{Introduction}

Stylized multi-view image generation aims to depict an object from multiple viewpoints with rich artistic expression, with applications in graphic design and digital content creation.
Existing multi-view methods \cite{Zero-1-to-3, ImageDream, Wonder3D, EpiDiff, MVDream, SPAD, VideoMV, V3D, SV3D, ViVid-1-to-3} typically fine-tune pretrained image \cite{sd} or video generation models \cite{SVD, ModelScope} on large-scale multi-view datasets \cite{MVImgNet,MVImgNet2,gbufferobjaverse}. This training paradigm provides strong viewpoint and cross-view structural priors, but its underlying datasets consist predominantly of real images or renderings of synthetic 3D assets \cite{Objaverse, TexVerse} and offer little systematic coverage of artistic appearance. Consequently, conventional multi-view generators remain limited in stylistic expressiveness and artistic diversity. Their supervision provides little direct coverage of artistic media, abstraction levels, material appearances, or rendering techniques. The lack of large-scale supervision that couples content, style, and view structure, together with a generator designed to use it, remains the central bottleneck for stylized multi-view generation.

Meanwhile, recent multimodal generative models \cite{BAGEL, Ovis-U1, OmniGen2, BLIP3-o, Nexus-Gen, gpt4o} have been trained on broad visual distributions and exhibit strong capabilities in both style understanding and image generation. These distributions encompass artistic media, rendering techniques, material appearances, and varying levels of abstraction that are underrepresented in conventional multi-view datasets. This creates a natural complementarity: multimodal generative models provide broad artistic knowledge, while multi-view data provide consistent content and viewpoint structure. The challenge is to turn this complementarity into scalable and reliable paired supervision.

Our data construction pipeline turns this complementarity into paired supervision by jointly conditioning a multimodal generative model on rendered multi-view structure and a style exemplar. The rendered views anchor object identity and viewpoint coverage, while the generative model contributes its rich artistic prior to stylize the complete set of views. This formulation transforms broadly learned style knowledge into candidate stylized multi-view training data at scale. However, direct generation alone does not yield reliable training data. We observe three severe and complementary failure modes: structural misalignment can violate the four-panel format, content leakage can transfer semantic elements from the style exemplar into the target object, and viewpoint irregularity can duplicate or omit canonical views. Because these failures require different forms of visual reasoning, a single generic quality score is inadequate. We therefore propose \textbf{StyleMV-Filter}, which uses CoT-enhanced multimodal reasoning \cite{COT} to detect structural and semantic defects. To assess viewpoint regularity without corresponding 3D ground truth, we introduce an attention-based viewpoint-regularity scorer, as generic VLMs do not consistently identify missing or duplicated canonical views. Applying this failure-aware filtering pipeline yields \textbf{StyleMV-300K}, a large-scale synthetic dataset containing more than 303K high-quality stylized multi-view images across 85 fine-grained style categories and 5,114 objects.

Building upon StyleMV-300K, we propose \textbf{StyleMV}, a unified end-to-end framework supporting both text-guided and image-text-guided stylized multi-view generation. Beyond using raw views to construct stylized targets, we reuse them as perceptual anchors during training. DINOv3-based perceptual supervision from the corresponding raw multi-view images couples expressive style supervision with an explicit structural reference to the source object. To enable controlled evaluation across conditioning settings, we also introduce \textbf{StyleMV-Bench}, which applies a unified protocol to the same object--style pairs in both tasks while covering diverse object categories and artistic styles.

Our main contributions are summarized as follows:
\begin{itemize}
\item We propose a scalable paradigm that converts multimodal style priors into stylized multi-view supervision. The paradigm integrates \textbf{StyleMV-Filter}, including a dedicated viewpoint-regularity scorer, to remove structurally and semantically invalid generations and yields \textbf{StyleMV-300K} with over 303K high-quality stylized multi-view images. To our knowledge, StyleMV-300K is the first large-scale synthetic stylized multi-view dataset.

\item We propose \textbf{StyleMV}, a unified framework for text-guided and image-text-guided stylized multi-view generation. It uses corresponding raw multi-view images as perceptual supervision to preserve object structure across stylized views while retaining rich stylistic expression.

\item We construct \textbf{StyleMV-Bench}, a unified benchmark spanning diverse object categories and artistic styles for controlled evaluation of both generation tasks.

\end{itemize}

\begin{figure*}[t]
    \centering
    \includegraphics[width=\textwidth]{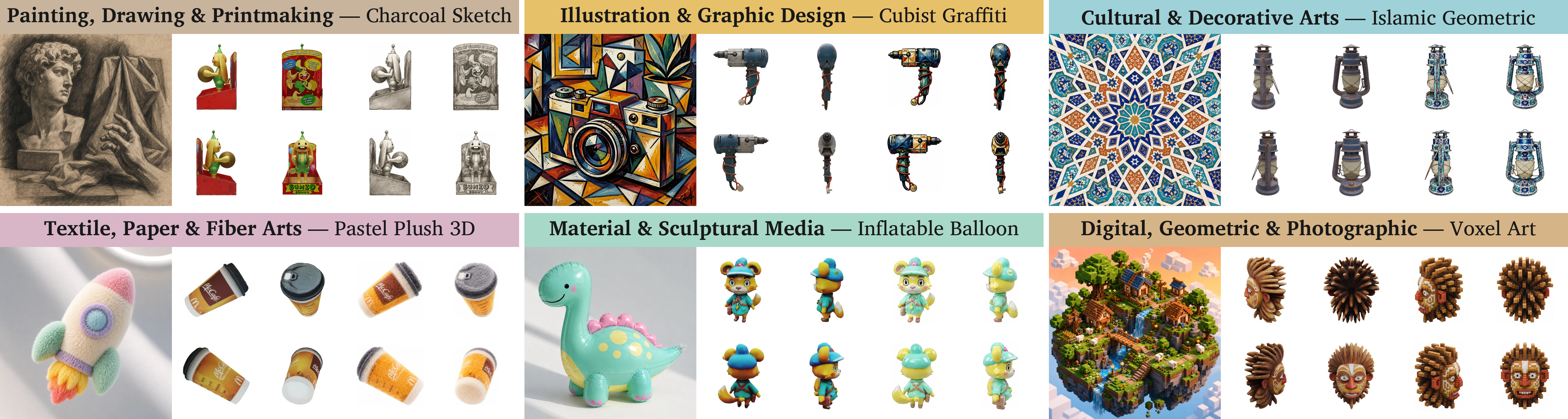}
    \caption{Representative examples from StyleMV-300K. Our dataset spans six major style families and 85 fine-grained style categories. Each triplet shows, from left to right, the style reference image, raw multi-view image, and stylized multi-view image.}
    \label{fig:dataset_overview}
\end{figure*}

\section{Related Work}
\noindent \textbf{Stylized Image Generation.}
Stylized image generation methods can be broadly categorized into style transfer and style-guided generation.
Style transfer focuses on generating stylized images from a specified content image, utilizing textual instructions \cite{OmniConsistency, OmniStyle, StyleShot} or style reference images \cite{OmniStyle, StyleShot} as guidance.
In contrast, style-guided generation aims to synthesize diverse images by extracting and applying the artistic characteristics of a given style exemplar \cite{IP-Adapter, StyleAlign, StyleAdapter, InstantStyle}.
Unified multimodal generative models \cite{BAGEL, Ovis-U1, OmniGen2, BLIP3-o, Nexus-Gen} and image generation frameworks such as GPT-Image \cite{gpt4o-image} increasingly support both paradigms within a single model. StyleMV extends this unified formulation to reference-guided multi-view generation from a style exemplar and text description, with an optional content reference image.

\noindent \textbf{Multi-View Stylized Image Generation.}
Existing multi-view image generation methods build viewpoint priors by fine-tuning pre-trained image generators \cite{Zero-1-to-3, ImageDream, Wonder3D, EpiDiff, MVDream, SPAD} and video generators \cite{VideoMV, V3D, SV3D, CAT3D, ViVid-1-to-3, IM-3D} on large-scale real-image collections or renderings of synthetic 3D assets \cite{MVImgNet,MVImgNet2,gbufferobjaverse,Objaverse}.
These data provide strong viewpoint priors but little systematic coverage of artistic appearance. Existing methods introduce style through task-specific LoRAs, attention fusion, or proxy objectives with geometric constraints \cite{MV-Adapter,LoRA,song2024style3d,ibrahimli2024muviecast,liu2024stylegaussian,zuo2024towards,wang2026styl3r}. These mechanisms adapt artistic appearance within existing multi-view or 3D representations. StyleMV instead broadens the supervision and introduces a matching conditioning formulation: it converts the broad artistic priors of multimodal generative models into high-quality paired stylized multi-view data and trains a unified reference-conditioned generator to learn expressive artistic appearance jointly with multi-view generation.

\begin{figure*}[t]
    \centering
    \includegraphics[width=0.98\textwidth]{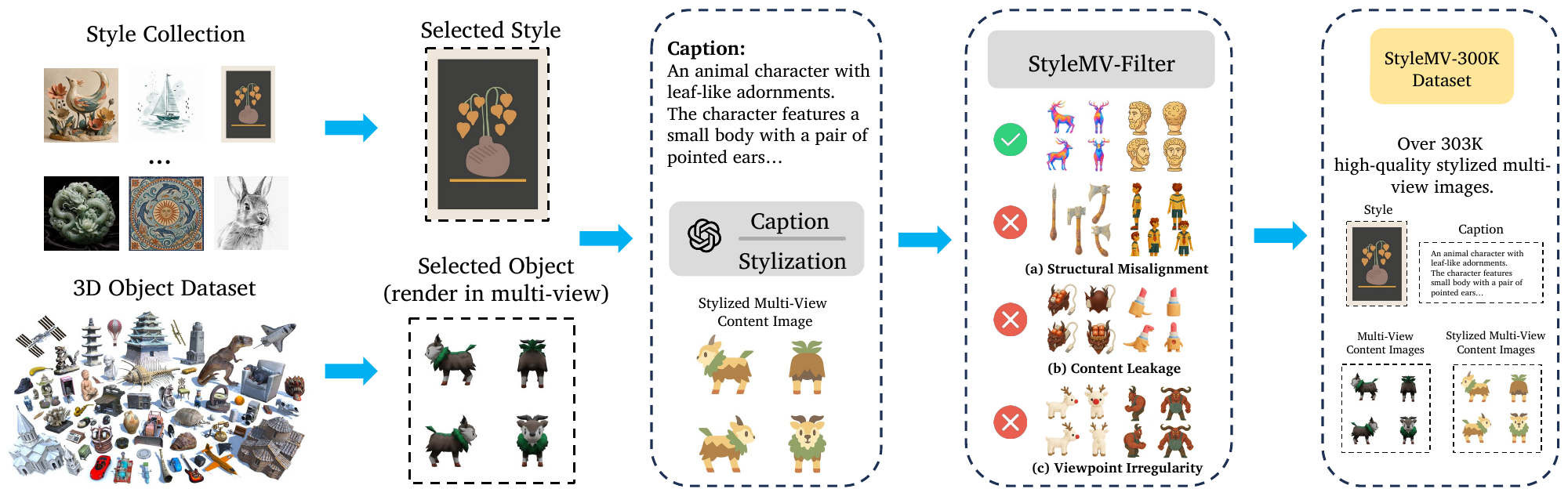}
    \caption{StyleMV-300K construction and quality control.
    GPT-4o captions multi-view renderings of 3D objects, and GPT-Image jointly stylizes each multi-view image using a style exemplar. StyleMV-Filter removes (a) structural misalignment, where the four-panel grid is malformed; (b) content leakage, where elements from the style exemplar alter object identity; and (c) viewpoint irregularity, identified by a dedicated scorer when canonical views are duplicated or missing. The resulting dataset contains over 303K high-quality stylized multi-view images.
    }
    \label{fig:dataset_process}
\end{figure*}

\section{StyleMV-300K Dataset}
StyleMV-300K converts the broad stylistic prior of multimodal generative models into structured supervision for stylized multi-view generation. This section describes its representation, scalable construction pipeline, and failure-aware quality control.

\subsection{Dataset Overview}
\label{dataset_overview}

StyleMV-300K is a large-scale synthetic dataset of stylized multi-view images. Each data entry is organized as a four-tuple $\langle I_s, I_{mv}, I_{smv}, T_p \rangle$, representing a style exemplar, a raw multi-view image, a stylized multi-view image, and a content caption, respectively.
As shown in \Cref{fig:dataset_overview}, StyleMV-300K comprises 303,576 stylized multi-view images spanning 5,114 objects and 85 fine-grained style categories.
The 85 fine-grained style categories are selected according to a multi-dimensional coverage principle that considers abstraction, artistic medium, brushwork, material appearance, color, and rendering technique, and are organized into six broad families by their dominant visual medium or rendering mechanism.
These dimensions span realistic and abstract, traditional and modern, hand-drawn and digital, and material-driven appearances such as wood, origami, knitted plush, and gold filigree.
Additional details are available in the supplementary material.

\subsection{Dataset Curation}
\label{dataset_curation}

We construct stylized multi-view data in a $2 \times 2$ view-grid representation. Conditioning a multimodal generative model on accurate raw multi-view renderings turns unconstrained multi-view synthesis into structure-guided joint stylization: the model contributes its artistic prior while the renderings anchor object identity and viewpoint coverage.
We collect 3D objects from large-scale 3D datasets \cite{Objaverse, TexVerse} and render transparent-background multi-view images. Subsequently, we employ GPT-4o \cite{gpt4o} to generate fine-grained object captions. We curate 85 style-reference images from AI-generated references and Style30K \cite{StyleTokenizer}, representing the fine-grained categories described above.
We jointly condition a multimodal generative model (GPT-Image in our implementation) on the multi-view grid and style exemplar to produce stylized multi-view candidates. Despite this structural conditioning, generated candidates can exhibit multiple severe failure modes that make them unusable for training. We therefore apply StyleMV-Filter before data retention.

\subsection{StyleMV-Filter}
\label{dataset_filtering}
We identify three primary failure modes in the generated results: \textbf{(a) Structural Misalignment}, \textbf{(b) Content Leakage}, and \textbf{(c) Viewpoint Irregularity} (see \Cref{fig:dataset_process}). To address them, we propose StyleMV-Filter, which combines CoT-enhanced reasoning for structural misalignment and content leakage with an attention-based viewpoint-regularity scorer. The three failure modes require complementary evidence: grid-level layout verification for structural alignment, cross-image semantic comparison for content leakage, and joint reasoning over the complete view set for viewpoint regularity.

\noindent\textbf{Structural Alignment.}
We verify that the stylized multi-view image preserves a valid $2 \times 2$ grid structure and contains exactly four view panels. Generated candidates with an incorrect view count or a malformed grid layout are flagged as structurally misaligned.

\noindent\textbf{Content Preservation.}
We assess whether stylization preserves content identity without importing semantic elements from the style exemplar. Object-level evidence is compared across the content, style, and stylized images, focusing on parts and geometry while ignoring appearance attributes. A generated candidate is flagged for content leakage when elements exclusive to the style exemplar appear in the output.

\begin{figure}[t]
    \centering
    \includegraphics[width=0.95\linewidth]{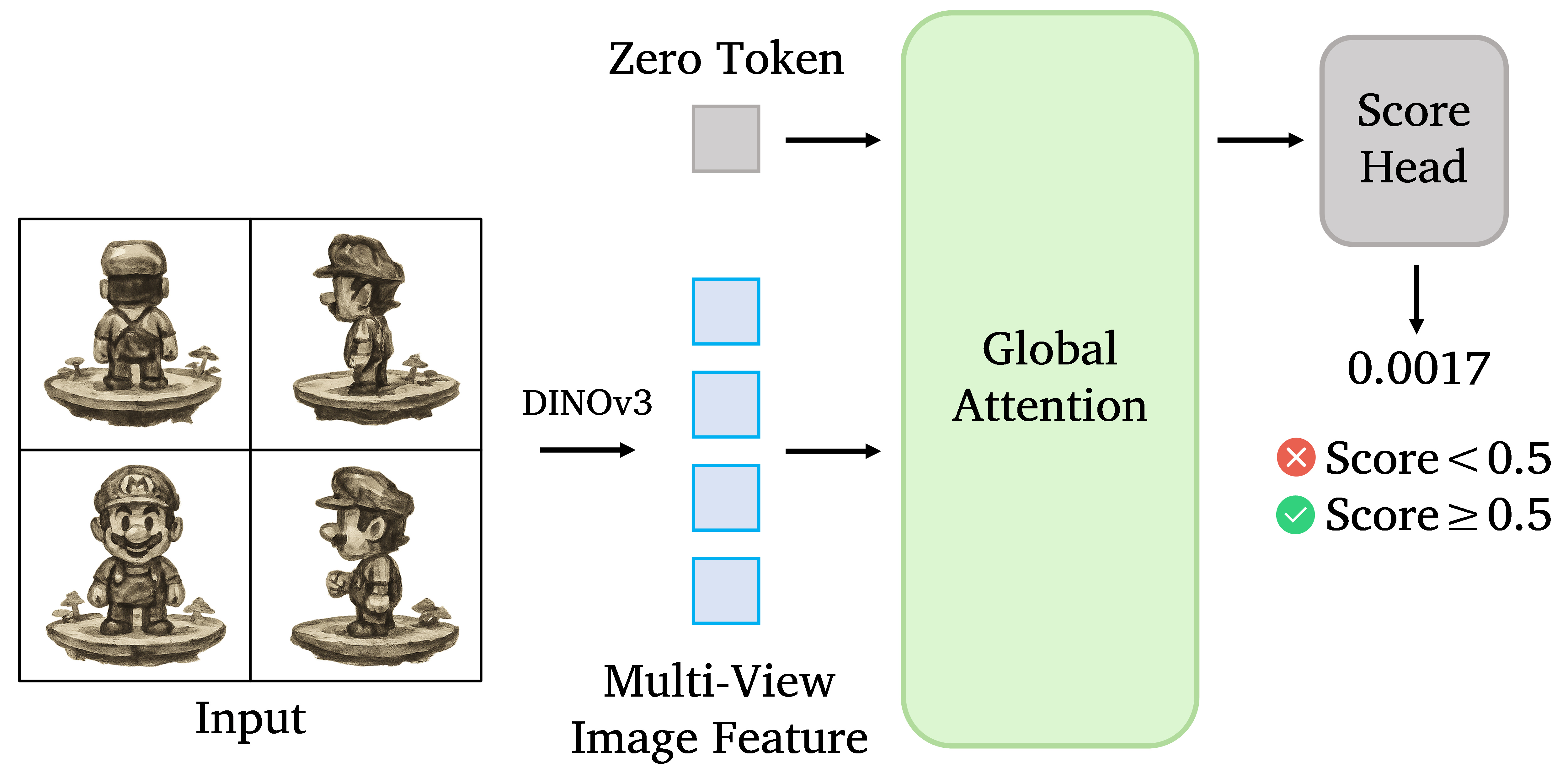}
    \caption{Viewpoint-regularity scorer. DINOv3 features from all constituent views and a score token interact through global attention; the updated token yields a scalar score for canonical-view regularity without requiring 3D ground-truth supervision.}
    \label{fig:architecture_filter}
\end{figure}

\noindent \textbf{Viewpoint Regularity.}
Assessing viewpoint regularity, i.e., identifying non-canonical multi-view results such as duplicated views, is challenging because it requires semantic reasoning rather than simple duplicate-view detection. For instance, the front and back views of axisymmetric objects (e.g., a wooden barrel) may appear nearly identical yet remain valid.
While VLM-based reasoning is used for structural alignment and content leakage, our observations show that viewpoint regularity remains difficult for both commercial and open-source VLMs, which do not assess it reliably. Moreover, no 3D ground-truth supervision is available in our setting for direct verification.
To address these challenges, we manually construct an annotated supervision set and propose an attention-based viewpoint-regularity scorer. The viewpoint-regularity task is defined independently of artistic style: validity requires a complete and non-duplicated set of canonical object views regardless of visual appearance.

Given a stylized multi-view image with constituent view panels $\{I_1, I_2, I_3, I_4\}$, we extract per-view features $f_i$ using DINOv3 \cite{dinov3}. These features are concatenated with a zero-initialized score token $s$ to form the joint input:
$F = [s; f_1; f_2; f_3; f_4].$
The concatenated sequence is processed by a global attention module that performs joint attention on the score token and all view tokens. The updated score token $s'$ is then passed through an MLP head to produce a scalar score:
$\hat{y} = \mathrm{MLP}(s')$,
where $\hat{y}$ is the logit for the viewpoint-regular class, with higher values indicating greater confidence in viewpoint regularity.
The model is trained using binary cross-entropy (BCE) loss:
\begin{equation}
\mathcal{L}_{\mathrm{BCE}} = -\frac{1}{N}\sum_{i=1}^{N}\left[y_i \log\sigma(\hat{y}_i) + (1 - y_i)\log(1 - \sigma(\hat{y}_i))\right],
\end{equation}
where $\sigma(\cdot)$ is the sigmoid function and $y_i \in \{0,1\}$ represents the binary supervision label ($1$ for regular viewpoints and $0$ for irregular ones).
The scorer is trained on manually annotated regular and irregular stylized multi-view images, augmented with rendered multi-view images as positive examples. Detailed data composition, balanced sampling, and architectural settings are provided in the supplementary material.

After automatic filtering, StyleMV-300K contains 303,576 stylized multi-view images covering 5,114 objects and 85 fine-grained style categories. Its consistent layout and explicit removal of irregular views provide structured supervision for learning canonical stylized multi-view generation. Additional dataset analysis is provided in the supplementary material.

\begin{figure}[t]
    \centering
    \includegraphics[width=\linewidth]{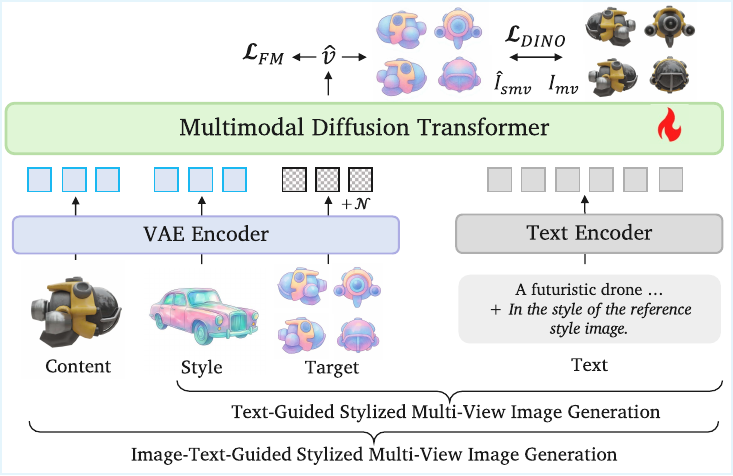}
    \caption{StyleMV framework. A shared MM-DiT token space jointly generates a stylized multi-view image from a style exemplar, text, and an optional content reference image. Perceptual supervision from the corresponding raw multi-view images anchors object structure during stylization.}
    \label{fig:architecture}
\end{figure}

\section{StyleMV}
\subsection{Overall Framework}
\label{architecture}

Building on \textbf{StyleMV-300K}, we introduce \textbf{StyleMV}, a unified end-to-end framework for \textit{text-guided} and \textit{image-text-guided} stylized multi-view generation, as illustrated in \Cref{fig:architecture}.
StyleMV generates stylized multi-view images $I_{smv}$ conditioned on a style exemplar $I_s$, a text prompt $T_p$, and an optional content reference image $I_c$. 
Our framework uses a Multimodal Diffusion Transformer (MM-DiT) backbone \cite{esser2024scaling}. The shared-grid representation places all view tokens in a common attention space, enabling the model to generate a complete multi-view image jointly rather than processing individual views independently.
Style features $h^s$ are extracted from the style exemplar $I_s$ using a VAE encoder, while the text prompt is encoded into text tokens $h^t$. 
In the \textit{image-text-guided} setting, the content reference image $I_c$ is encoded by the same VAE to obtain additional content features $h^c$. 
We denote the concatenated conditioning tokens as
\begin{equation}
C =
\begin{cases}
[h^t; h^s], & \text{text-guided}, \\
[h^t; h^s; h^c], & \text{image-text-guided},
\end{cases}
\end{equation}
where $[\cdot;\cdot]$ denotes the concatenation of features.
During training, the target image is first encoded by the VAE encoder into a latent representation $z_{smv}$. 
Noise is then added to construct latent states along the diffusion trajectory. 
At timestep $t$, the noisy latent is defined as
\(
z_t = (1 - t)z_{smv} + t z_0,
\)
where $z_0 \sim \mathcal{N}(0, I)$ denotes Gaussian noise.
Under the flow-matching formulation, the model learns to predict the velocity field along the linear interpolation between the data latent and Gaussian noise. 
Let $u_\theta(\cdot)$ denote the neural network parameterized by $\theta$, and $u_\theta(z_t, t, C)$ denote the predicted velocity, which we write as $\hat{v}_t$.
The ground-truth velocity is given by
\(
v_t = z_0 - z_{smv} .
\)
The model is trained using a mean squared error objective

\begin{equation}
\mathcal{L}_{FM} =
\mathbb{E}_{t,z_0,z_{smv},C}
\left[
\left\|
u_\theta(z_t,t,C) - v_t
\right\|_2^2
\right].
\end{equation}

\subsection{Perceptual Supervision with Raw Multi-View Images}
The corresponding raw multi-view images provide a stable reference for object identity and viewpoint relationships before stylization. We therefore use them as perceptual anchors, complementing the flow-matching objective with structural guidance.
Specifically, using the predicted velocity $\hat{v}_t$, a one-step reconstruction of the latent can be obtained as
\(
\hat{z}_{smv} = z_t - t \cdot \hat{v}_t .
\)
The reconstructed latent is then decoded into the image space to obtain the predicted stylized multi-view image $\hat{I}_{smv}$.
We compute the perceptual similarity loss using DINOv3.
Let $\Phi(\cdot)$ denote the DINOv3 feature extractor. We extract patch-level features from the predicted and raw multi-view images:
$f_p = \Phi(\hat{I}_{smv})$,
$f_g = \Phi(I_{mv}).$
The perceptual loss is defined using cosine similarity:
\begin{equation}
\mathcal{L}_{\mathrm{perc}}
=
\frac{1}{N}
\sum_{i=1}^{N}
\left(
1 -
\frac{f_p^{(i)} \cdot f_g^{(i)}}
{\|f_p^{(i)}\| \|f_g^{(i)}\|}
\right),
\end{equation}
where $N$ denotes the number of feature patches.
The final training objective combines the flow-matching loss and the perceptual loss:
\begin{equation}
\mathcal{L}
=
\mathcal{L}_{FM}
+
\lambda\mathcal{L}_{\mathrm{perc}},
\end{equation}
where $\lambda$ is a weight that balances the perceptual supervision with the flow-matching objective.

\section{Experimental Results}
We evaluate StyleMV under a shared protocol for text-guided and image-text-guided stylized multi-view generation, using StyleMV-Bench to ensure consistent content and style coverage across both tasks.

\subsection{Experimental Settings}
\noindent \textbf{Implementation Details.}
We adopt the pretrained FLUX.2-klein-4B model \cite{flux22025} as the backbone and train it under both text-guided and image-text-guided settings.
We train on the full StyleMV-300K dataset. Each stylized multi-view image is stored as a $1024 \times 1024$ grid of four $512 \times 512$ view panels. Two corresponding raw single-view images, each used as a reference condition, are paired separately with the same style exemplar, caption, and target, yielding 607,152 image-text-guided training instances from 303,576 stylized multi-view images. Dropping the content reference with a probability of 30\% enables the same model to learn text-only guidance.
For dataset filtering, structural alignment is assessed using Gemini 2.5 \cite{gemini2.5}, content leakage using GPT-4o \cite{gpt4o}, and viewpoint regularity using our attention-based viewpoint-regularity scorer.
StyleMV is trained for 40K steps with a global batch size of 64. We apply LoRA \cite{LoRA} with rank 512, a learning rate of $5 \times 10^{-5}$, and $\lambda=0.2$. All experiments are conducted on 32 NVIDIA H100 GPUs.

\noindent \textbf{StyleMV-Bench.}
We construct StyleMV-Bench as a unified evaluation benchmark for both generation tasks. It combines 50 content objects with 60 style-reference images, yielding 3,000 content--style combinations with broad semantic and artistic coverage. The same combinations are used in both tasks: content is specified by text in the text-guided setting and additionally by an image reference in the image-text-guided setting. All 50 objects and 60 style-reference images are held out from training.

\begin{figure*}[t]
    \centering
    \includegraphics[width=\textwidth]{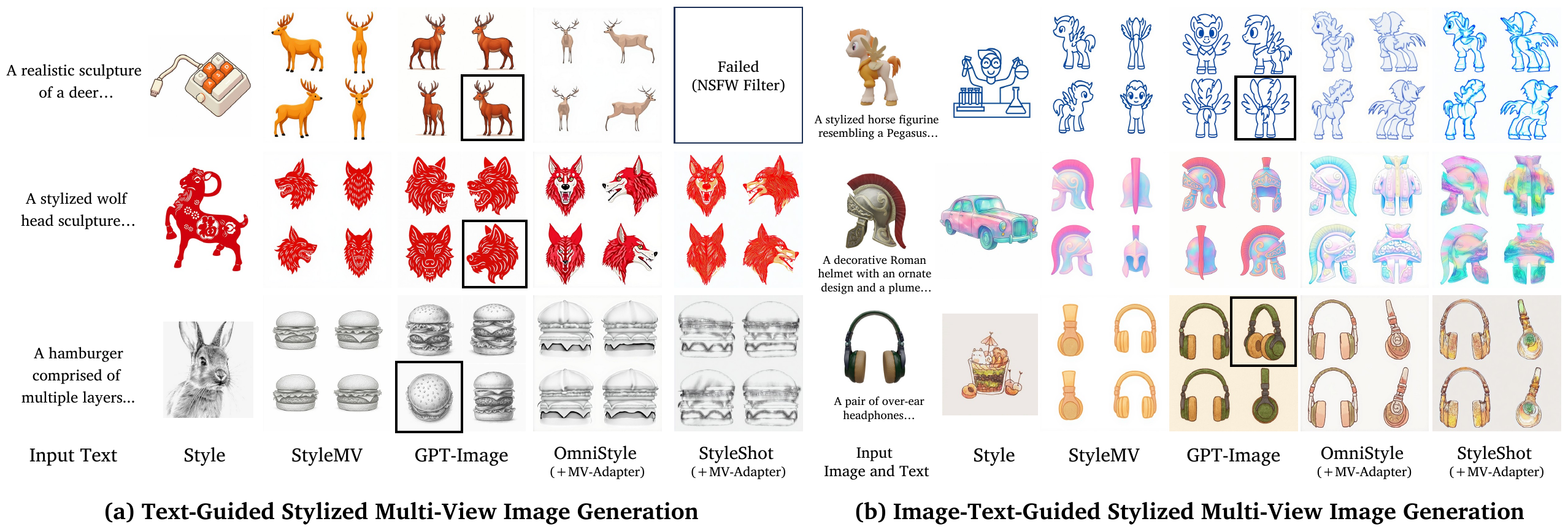}
    \caption{Qualitative comparison of (a) text-guided and (b) image-text-guided stylized multi-view generation. StyleMV preserves content, style, and canonical view coverage; highlighted GPT-Image cases contain duplicated or missing viewpoints.
    }
    \label{fig:results}
\end{figure*}

\noindent \textbf{Evaluation Metrics.}
We evaluate the results in terms of multi-view consistency and visual fidelity. Because ground-truth stylized 3D geometry and target views are unavailable, we adopt a reconstruction-and-reprojection protocol. For each output, we jointly reconstruct the generated multi-view image into a single 3D proxy using the same frozen Trellis model \cite{xiang2025structured} and identical settings for all methods. We then render the proxy from the corresponding canonical viewpoints and compare the renderings with the generated view panels. We quantify this agreement using CLIP-Score$^{\mathrm{MV}}$ for perceptual correspondence and SSIM for image-level structural correspondence. These scores support relative comparison under a fixed reconstruction protocol; our user study additionally considers view completeness and perceived cross-view consistency. For visual fidelity, CLIP-based metrics \cite{CLIP} measure content preservation, while CSD \cite{csd} measures style fidelity. Specifically, CLIP-Score$^{\mathrm{T}}$ measures text--image alignment in the text-guided setting. CLIP-Score$^{\mathrm{I}}$ measures similarity to the input content image in the image-text-guided setting, and CSD measures similarity to the style exemplar.

\begin{table*}[t]
  \centering
  \begingroup
  \small
  \setlength{\tabcolsep}{1.25pt}
  \begin{tabular}{@{}l|cccccc|cccccc@{}}
    \toprule
    \multirow{2}{*}{\textbf{Method}}
    & \multicolumn{6}{c|}{\textbf{Text-guided Task}}
    & \multicolumn{6}{c}{\textbf{Image-text-guided Task}} \\
    \cmidrule(lr){2-7}\cmidrule(l){8-13}
    & \textbf{CLIP$^{\mathrm{MV}}$} & \textbf{SSIM} & \textbf{CLIP$^{\mathrm{T}}$} & \textbf{CSD} & \textbf{Top-1} & \textbf{Top-2}
    & \textbf{CLIP$^{\mathrm{MV}}$} & \textbf{SSIM} & \textbf{CLIP$^{\mathrm{I}}$} & \textbf{CSD} & \textbf{Top-1} & \textbf{Top-2} \\
    \midrule
    OmniStyle (+MV-A)*
    & 0.8547 & 0.7041 & --- & --- & --- & ---
    & 0.8402 & 0.6750 & --- & --- & --- & --- \\
    \midrule
    StyleShot (+MV-A)
    & 0.8484 & 0.6908 & 0.2307 & 0.3930 & 16.56\% & 39.37\%
    & 0.8388 & 0.6632 & 0.7771 & 0.4012 & 15.00\% & 35.78\% \\
    OmniStyle (+MV-A)
    & 0.8517 & 0.6958 & 0.2210 & 0.3513 & 17.03\% & 45.78\%
    & 0.8414 & 0.6675 & 0.7831 & 0.3551 & 23.91\% & 54.54\% \\
    GPT-Image
    & 0.8692 & 0.6552 & 0.2605 & 0.3120 & 18.75\% & 40.78\%
    & 0.8611 & 0.6598 & 0.7781 & 0.3863 & 30.31\% & \textbf{54.84\%} \\
    GPT-Image-2.5
    & 0.9102 & 0.7031 & \textbf{0.2763} & 0.3236 & --- & ---
    & 0.9046 & 0.7240 & 0.8232 & 0.4177 & --- & --- \\
    Nano-Banana-2.1
    & 0.8881 & 0.6730 & 0.2664 & 0.3236 & --- & ---
    & 0.8891 & 0.7010 & 0.8161 & 0.3778 & --- & --- \\
    \midrule
    \textbf{StyleMV (w/o Perc. Sup.)}
    & 0.9061 & 0.7367 & 0.2576 & 0.3813 & --- & ---
    & 0.8997 & 0.7471 & 0.8142 & 0.4158 & --- & --- \\
    \textbf{StyleMV}
    & \textbf{0.9145} & \textbf{0.7416} & 0.2622 & \textbf{0.3989} & \textbf{47.66\%} & \textbf{74.07\%}
    & \textbf{0.9074} & \textbf{0.7499} & \textbf{0.8247} & \textbf{0.4178} & \textbf{30.78\%} & \textbf{54.84\%} \\
    \bottomrule
  \end{tabular}%
  \endgroup
  \caption{Quantitative comparison across text-guided and image-text-guided stylized multi-view generation.}
  \label{table:text_result}
\end{table*}

\noindent \textbf{Comparison Methods.}
Our direct generation baselines are GPT-Image \cite{gpt4o-image}, GPT-Image-2.5, and Nano-Banana-2.1.
For the two-stage baselines, MV-Adapter \cite{MV-Adapter} first generates the four canonical views from a text prompt or content image. OmniStyle \cite{OmniStyle} or StyleShot \cite{StyleShot} then stylizes the complete $2 \times 2$ grid, providing a shared stylization context across views. We denote these baselines as OmniStyle (+MV-A) and StyleShot (+MV-A). We additionally report OmniStyle (+MV-A)*. This variant stylizes each view independently to match the native setting of single-image style transfer and is evaluated only for multi-view consistency.

\subsection{Qualitative Evaluation}
\Cref{fig:results} compares the methods on (a) text-guided and (b) image-text-guided stylized multi-view generation.
The two-stage baselines apply style after multi-view generation, but their transformations are often weak or uneven across the grid. StyleMV preserves canonical view coverage and recognizable content while producing stronger and richer style expression.

\subsection{Quantitative Evaluation}
StyleMV leads both tasks in CLIP-Score$^{\mathrm{MV}}$, SSIM, and CSD, and also leads in CLIP-Score$^{\mathrm{I}}$ (\Cref{table:text_result}).

\subsection{User Study}

For each case, participants produced one overall ranking of the four methods by jointly considering four criteria: (1) \textbf{Completeness of Views}, (2) \textbf{Viewpoint Consistency}, (3) \textbf{Content Relevance}, and (4) \textbf{Style Consistency}. Options appeared in random order.
We surveyed 32 participants, each of whom evaluated 20 content--style cases per task, yielding 2,560 method-level rank assignments per task.
As shown in \Cref{table:text_result}, we report the percentages for top-1 and combined top-2 rankings.
Participants ranked StyleMV first in 47.66\% of text-guided trials, compared with 18.75\% for GPT-Image. The two methods received similar Top-1 rates with image and text guidance.
Additional details are provided in the supplementary material.

\begin{figure}[t]
    \centering
    \includegraphics[width=0.94\linewidth]{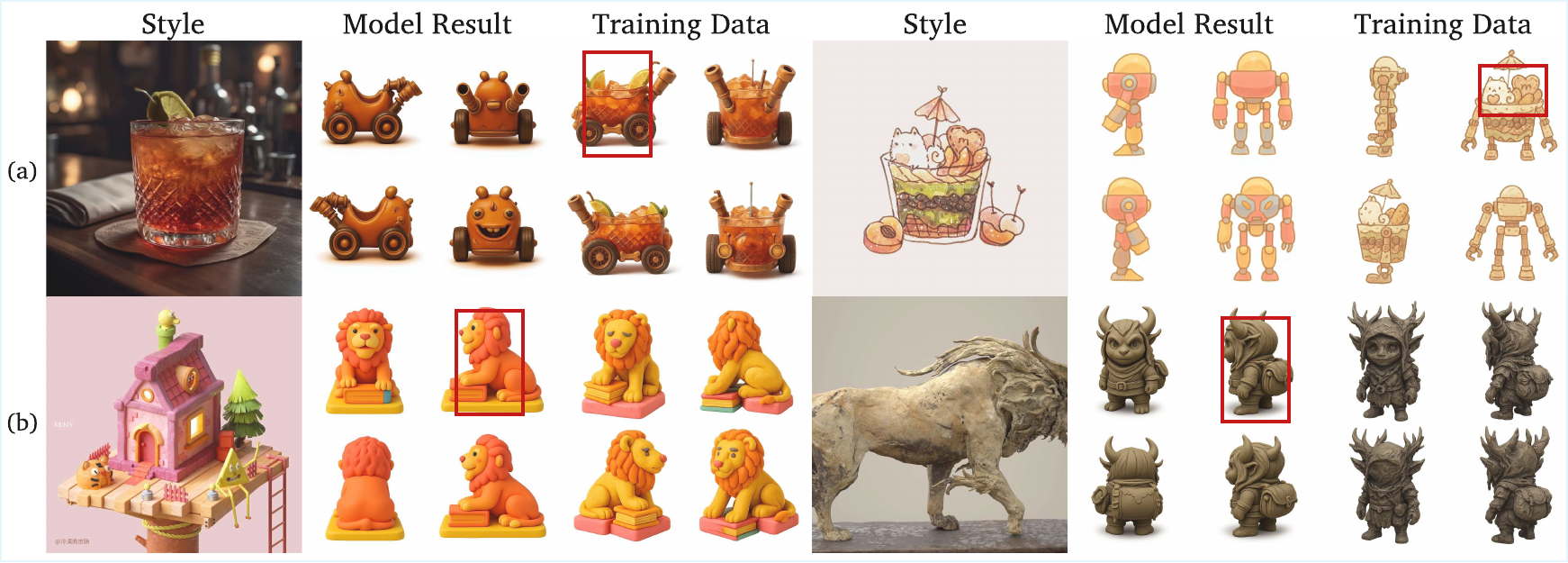}
    \caption{Qualitative analysis of StyleMV-Filter. Isolated content leakage in contaminated training data is not reproduced in (a), whereas recurring viewpoint irregularity persists in (b).}
    \label{fig:ablation_filter}
\end{figure}

\subsection{Ablation Study}
\noindent \textbf{StyleMV-Filter.}
We compare training on 100K successful text-guided generations with training on a shuffled mixture of the same 100K examples and 34K failed generations.
\Cref{fig:ablation_filter} qualitatively illustrates how different failure modes may affect the learned generation patterns. We find that isolated content leakage is not consistently reproduced by the trained model. We attribute this behavior to each object being paired with multiple style variants, which allows the clean variants to provide repeated structural supervision and reduce the influence of occasional errors. In contrast, viewpoint irregularity can recur across several variants of the same object and remain visible in the learned output pattern. This observation motivates filtering persistent structural errors that cannot be sufficiently mitigated by clean variants alone.
For quantitative comparison, we use CLIP-Score$^{\mathrm{MV}}$ and SSIM under the fixed reconstruction-and-reprojection protocol described above. As shown in \Cref{table:ablation_study}, training with filtered data improves both metrics. Together, the quantitative results and qualitative observations demonstrate that excluding failed generations provides cleaner and more reliable structural supervision for canonical multi-view generation.
\begin{table}[t]
\centering
\begin{tabular}{@{}lcc@{}}
\toprule
\textbf{Training Data} &
\textbf{CLIP-Score$^{\mathrm{MV}}$} $\uparrow$ &
\textbf{SSIM} $\uparrow$ \\
\midrule
Contaminated & 0.8887 & 0.7347 \\
Filtered & \textbf{0.8955} & \textbf{0.7490} \\
\bottomrule
\end{tabular}
\caption{Effect of training-data filtering on learned multi-view structure.}
\label{table:ablation_study}
\medskip

\includegraphics[width=0.86\linewidth]{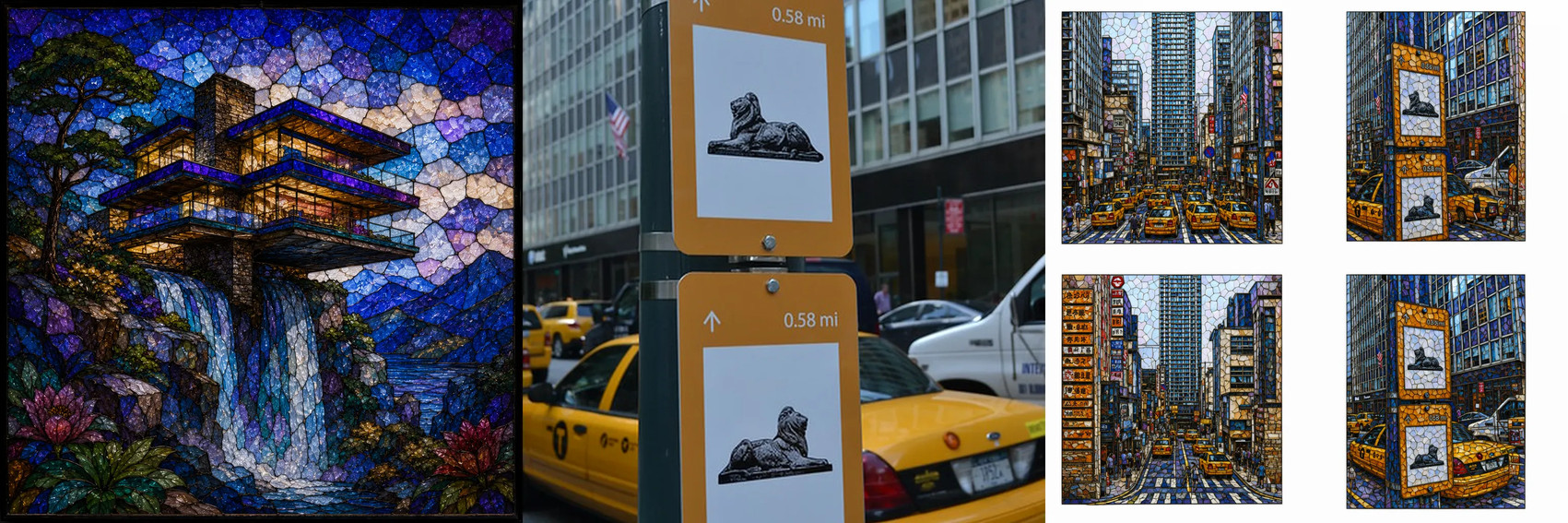}
\captionof{figure}{Limitation. StyleMV is currently less robust for scene-level stylized multi-view generation. From left to right: style reference, content reference, and generated result.}
\label{fig:scene_limitation}
\end{table}

\noindent \textbf{Perceptual Supervision with Raw Multi-View Images.}
To isolate the effect of perceptual supervision, we train a separate ablation model on the complete training set using the same settings, with only the DINOv3-based perceptual loss removed. As shown in \Cref{table:text_result}, perceptual supervision improves all four automatic metrics in both tasks. These include CLIP-Score$^{\mathrm{MV}}$ and SSIM for multi-view consistency, CLIP-Score$^{\mathrm{T}}$ or CLIP-Score$^{\mathrm{I}}$ for content alignment, and CSD for style fidelity.

\section{Conclusion}
We present a scalable data-driven approach to high-quality stylized multi-view image generation by combining broad artistic priors with consistent multi-view structure.
StyleMV-Filter enables the construction of StyleMV-300K, comprising over 303K high-quality stylized multi-view images across 85 fine-grained styles and 5,114 objects.
Trained on this dataset, StyleMV supports text-guided and image-text-guided generation with perceptual supervision from corresponding raw multi-view images.
StyleMV-Bench provides a unified evaluation protocol for both tasks; extensive experiments show that StyleMV generates high-quality, consistent multi-view images with rich stylistic expression.

\paragraph{Limitations.}
StyleMV currently focuses on object-centric generation; \Cref{fig:scene_limitation} illustrates reduced robustness on complex scenes. Scene-level extension remains future work.

\bibliography{main}

\clearpage
\onecolumn


\section*{Supplementary material}

# Supplementary

# StyleMV: Towards High-Quality Stylized Multi-View Image Generation

This supplementary material is organized as follows:

- Appendix A documents the composition, taxonomy, and construction of StyleMV-300K.
- Appendix B details the composition and evaluation protocol of StyleMV-Bench.
- Appendix C provides additional experimental analysis.

## A StyleMV-300K Dataset

As far as we know, StyleMV-300K is the first large-scale synthetic stylized multi-view dataset organized as ⟨style reference image, raw multi-view image, stylized multi-view image, content caption⟩.

**Dataset Composition and Counting Protocol.** StyleMV-300K contains 303,576 high-quality stylized multi-view images spanning 5,114 objects and 85 fine-grained style categories. Each image is stored in a $2 \times 2$ layout. For image-text-guided training, every stylized multi-view image is paired separately with two corresponding raw single-view content references, yielding 607,152 training instances; text-guided training uses the 303,576 stylized multi-view images directly.

**Style Taxonomy and Distribution.** We select the 85 fine-grained categories using a multi-dimensional coverage principle that considers abstraction, artistic medium, brushwork, material appearance, color, and rendering technique. We organize them into six broad families according to their dominant visual medium or rendering mechanism: painting and printmaking, illustration and graphic design, cultural and decorative arts, textile and paper craft, sculptural materials, and digital or geometric media. This organization captures complementary mechanisms of stylization rather than treating diversity as a flat list of named art categories. Each category is represented by a concrete style-reference image used during data construction. The references are curated from AI-generated images and Style30K. Tables 1 and 2 provide the complete taxonomy and stylized multi-view image counts. Counts vary because StyleMV-Filter accepts or rejects each generated object–style result independently.

**Content and Object Distribution.** We group the 5,114 objects into nine semantic families based on their captions, as summarized in Table 3. Each object is represented across multiple style variants, providing broad object–style coverage in StyleMV-300K.

**Data Sources and Curation.** In the dataset curation process, we first select 3D objects from Objaverse and TexVerse, then render raw multi-view images with transparent backgrounds. Next, we use GPT-4o to generate detailed textual descriptions for each object, which are further used as prompts for text-guided stylization across multiple views, as shown in Figure 2a. To encourage stylistic diversity, we curate 85 style-reference images from AI-generated references and Style30K. These references cover a broad range of artistic media and rendering mechanisms, as detailed by the taxonomy above. Data generation is the capability-critical stage of our curation pipeline: it requires expressive reference-guided stylization while preserving the $2 \times 2$ layout and object identity. We therefore use GPT-Image, whose multi-view stylization capability is the key model dependency in our current implementation (Figure 2b). Each generated image is stored as a $1024 \times 1024$ grid comprising four $512 \times 512$ view panels.

**Financial Cost.** The estimated API cost of constructing StyleMV-300K is approximately $3,530: about $2,560 for stylized multi-view generation and $970 for automated data filtering, corresponding to approximately $0.012 per retained stylized multi-view image.

**StyleMV-Filter.** It assesses structural alignment, content preservation, and viewpoint regularity. In contrast to data generation, structural alignment and content preservation are verification tasks that require general spatial-layout and cross-image semantic reasoning rather than a specific commercial model. Our implementation uses CoT-enhanced Gemini 2.5 for layout verification and GPT-4o for content-leakage detection. Because reliably assessing the complete canonical-view set remains difficult for both commercial and open-source VLMs, we train the dedicated viewpoint-regularity scorer described below. Figure 3 provides representative examples.

**Viewpoint-Regularity Scorer Architecture.** We split each generated $2 \times 2$ grid into four $512 \times 512$ panels and encode them independently with a frozen DINOv3 ViT-H/16+ backbone. Their patch tokens retain the original grid coordinates and interact through two cross-view Transformer blocks with global self-attention and two-dimensional rotary positional embeddings. An aggregation token and a linear sigmoid head then predict viewpoint regularity.

**Implementation Details.** The annotated pool contains approximately 5K viewpoint-irregular stylized multi-view images, 40K viewpoint-regular stylized multi-view images, and 5K rendered positive examples. The stylized positives cover diverse appearances, while the rendered examples provide clean canonical-view structure. Each mini-batch contains equal numbers of regular and irregular examples. We freeze DINOv3, optimize the cross-view Transformer and classification head using binary cross-entropy with logits, and apply a fixed threshold of 0.5.

Table 1: Style taxonomy of StyleMV-300K. The six families organize 85 fine-grained style categories by their dominant visual medium or rendering mechanism.

| **Style family** | **Fine-grained style categories** |
| --- | --- |
| Painting, Drawing, and Printmaking | Academic Charcoal Study; Children’s Crayon Drawing; Chinese Gongbi Painting; Classical Etching Print; Classical Fresco Painting; Cottagecore Watercolor Illustration; Detailed Graphite Pencil Drawing; Detailed Pen-and-Ink Sketch; Expressive Editorial Charcoal; Hand-Outlined Watercolor Illustration; Impasto Palette-Knife Painting; Impressionist Painting; Layered Sand Painting; Loose Expressive Watercolor; Minimal Contour Line Drawing; Nordic Minimalist Watercolor Illustration; Pastel Gradient Watercolor Illustration; Pointillist Painting; Textured Oil Painting; Traditional Chinese Ink-Wash Painting; Van Gogh-Inspired Impasto Painting; Vibrant Watercolor Painting; Woodcut Print |
| Illustration and Graphic Design | 1990s Retro Anime; Bold Flat-Vector Illustration; Cobra-Style Naive Art; Crayon-Drawn Storybook Cartoon; Cubist Graffiti Illustration; Detailed Manga Line Art; Geometric Color-Block Illustration; Layered Floral-Collage Illustration; Long-Shadow Flat Icon Illustration; Manga Halftone Noir Illustration; Mid-Century Minimalist Poster; Modern Folk Flat Illustration; Monoline Blue Vector Illustration; Organic Flat-Vector Illustration; Outlined Flat-Vector Icon; Pop Street-Graffiti Illustration; Psychedelic Maximalist Illustration; Psychedelic Pop Illustration; Soft-Pastel Hand-Drawn Illustration; Warm-Toned Cartoon Illustration; Whimsical Pastel Storybook Illustration |
| Cultural and Decorative Arts | Baroque Gold-Filigree Sculpture; Blue-and-White Porcelain; Cloisonne Enamel; East Asian Lacquerware; Islamic Geometric Ornament; Japanese Ukiyo-e Print; Mexican Alebrije Sculpture; Mosaic Tile Art; Mother-of-Pearl Inlay; Ornate Jade Carving; Portuguese Azulejo Tile; Russian Khokhloma Ornament; Stained-Glass Ornament |
| Textile, Paper, and Fiber Arts | Denim Soft-Sculpture Rendering; Embroidered Floral Textile; Faux-Fur Material; Layered Paper-Craft Illustration; Minimal White Origami; Needle-Felted Diorama; Paper-Pulp Folk Sculpture; Pastel Plush 3D Rendering; Patchwork Quilt; Rattan Weaving; Traditional Chinese Papercut; Velvet Upholstery; White Knitted Plush |
| Material and Sculptural Media | Carved-Wood Sculpture; Colorful Claymation Miniature; Crystal-Encrusted Sculpture; Dark-Fantasy Sculpture; Decorative Epoxy-Resin Casting; Inflatable Balloon Sculpture; Mirror-Chrome Sculpture; Neon Acrylic Sculpture; Terrazzo Material; Translucent Jelly Material |
| Digital, Geometric, and Photographic Media | Low-Poly Geometric Illustration; Minimalist 3D Illustration; Pastel Cel-Shaded Illustration; Photorealistic Studio Photography; Voxel Art |

Table 3: Semantic object taxonomy used to summarize the 5,114 objects in StyleMV-300K. Categories are assigned from object captions using the reproducible rules released with the dataset statistics.

| **Object family** | **Definition** |
| --- | --- |
| Human-shaped Objects | Humanoid characters, figurines, dolls, mannequins, busts, statues, robots, and mechs. |
| Animals | Real, stylized, robotic, and mythical animal-shaped assets. |
| Daily-use Objects | Household and personal objects, tools, weapons, armor, industrial equipment, and technical apparatus. |
| Furniture | Seating, tables, storage furniture, beds, shelving, and interior fixtures. |
| Buildings and Outdoor Assets | Buildings, architectural components, monuments, bridges, infrastructure, and outdoor structures. |
| Transportation | Road, rail, air, water, military, construction, and space vehicles. |
| Plants and Natural Forms | Plants, flowers, trees, fungi, rocks, and other natural-form assets. |
| Food and Drink | Prepared food, desserts, fruit, vegetables, beverages, and food-shaped assets. |
| Electronics | Consumer electronics, computers, cameras, audio devices, lighting, clocks, household appliances, and robotic devices. |

Table 2: Stylized multi-view image counts for all 85 fine-grained style categories in StyleMV-300K.

| Fine-grained style category | Images | Fine-grained style category | Images |
|---|---|---|---|
| 1990s Retro Anime | 3,606 | Minimal Contour Line Drawing | 3,931 |
| Academic Charcoal Study | 3,595 | Minimal White Origami | 3,580 |
| Baroque Gold-Filigree Sculpture | 2,889 | Minimalist 3D Illustration | 3,655 |
| Blue-and-White Porcelain | 3,599 | Mirror-Chrome Sculpture | 3,611 |
| Bold Flat-Vector Illustration | 3,594 | Modern Folk Flat Illustration | 3,597 |
| Carved-Wood Sculpture | 3,580 | Monoline Blue Vector Illustration | 4,465 |
| Children’s Crayon Drawing | 3,602 | Mosaic Tile Art | 3,607 |
| Chinese Gongbi Painting | 3,263 | Mother-of-Pearl Inlay | 3,610 |
| Classical Etching Print | 3,616 | Needle-Felted Diorama | 3,615 |
| Classical Fresco Painting | 3,612 | Neon Acrylic Sculpture | 3,601 |
| Cloisonne Enamel | 3,618 | Nordic Minimalist Watercolor Illustration | 3,593 |
| Cobra-Style Naive Art | 3,603 | Organic Flat-Vector Illustration | 4,219 |
| Colorful Claymation Miniature | 3,818 | Ornate Jade Carving | 3,599 |
| Cottagecore Watercolor Illustration | 3,610 | Outlined Flat-Vector Icon | 4,066 |
| Crayon-Drawn Storybook Cartoon | 3,598 | Paper-Pulp Folk Sculpture | 3,607 |
| Crystal-Encrusted Sculpture | 3,600 | Pastel Cel-Shaded Illustration | 3,547 |
| Cubist Graffiti Illustration | 3,604 | Pastel Gradient Watercolor Illustration | 3,568 |
| Dark-Fantasy Sculpture | 2,930 | Pastel Plush 3D Rendering | 3,592 |
| Decorative Epoxy-Resin Casting | 3,609 | Patchwork Quilt | 3,611 |
| Denim Soft-Sculpture Rendering | 3,603 | Photorealistic Studio Photography | 3,223 |
| Detailed Graphite Pencil Drawing | 4,003 | Pointillist Painting | 3,607 |
| Detailed Manga Line Art | 3,607 | Pop Street-Graffiti Illustration | 3,609 |
| Detailed Pen-and-Ink Sketch | 3,599 | Portuguese Azulejo Tile | 3,611 |
| East Asian Lacquerware | 3,600 | Psychedelic Maximalist Illustration | 3,602 |
| Embroidered Floral Textile | 3,597 | Psychedelic Pop Illustration | 3,605 |
| Expressive Editorial Charcoal | 3,612 | Rattan Weaving | 3,586 |
| Faux-Fur Material | 3,606 | Russian Khokhloma Ornament | 3,585 |
| Geometric Color-Block Illustration | 3,381 | Soft-Pastel Hand-Drawn Illustration | 2,902 |
| Hand-Outlined Watercolor Illustration | 3,763 | Stained-Glass Ornament | 3,604 |
| Impasto Palette-Knife Painting | 3,616 | Terrazzo Material | 3,600 |
| Impressionist Painting | 3,606 | Textured Oil Painting | 1,446 |
| Inflatable Balloon Sculpture | 3,593 | Traditional Chinese Ink-Wash Painting | 4,602 |
| Islamic Geometric Ornament | 3,606 | Traditional Chinese Papercut | 3,316 |
| Japanese Ukiyo-e Print | 3,610 | Translucent Jelly Material | 3,610 |
| Layered Floral-Collage Illustration | 4,353 | Van Gogh-Inspired Impasto Painting | 3,603 |
| Layered Paper-Craft Illustration | 3,612 | Velvet Upholstery | 3,594 |
| Layered Sand Painting | 3,600 | Vibrant Watercolor Painting | 3,377 |
| Long-Shadow Flat Icon Illustration | 2,971 | Voxel Art | 3,599 |
| Loose Expressive Watercolor | 2,321 | Warm-Toned Cartoon Illustration | 3,407 |
| Low-Poly Geometric Illustration | 3,607 | Whimsical Pastel Storybook Illustration | 3,881 |
| Manga Halftone Noir Illustration | 3,607 | White Knitted Plush | 2,980 |
| Mexican Alebrije Sculpture | 3,581 | Woodcut Print | 3,584 |
| Mid-Century Minimalist Poster | 4,369 | | |

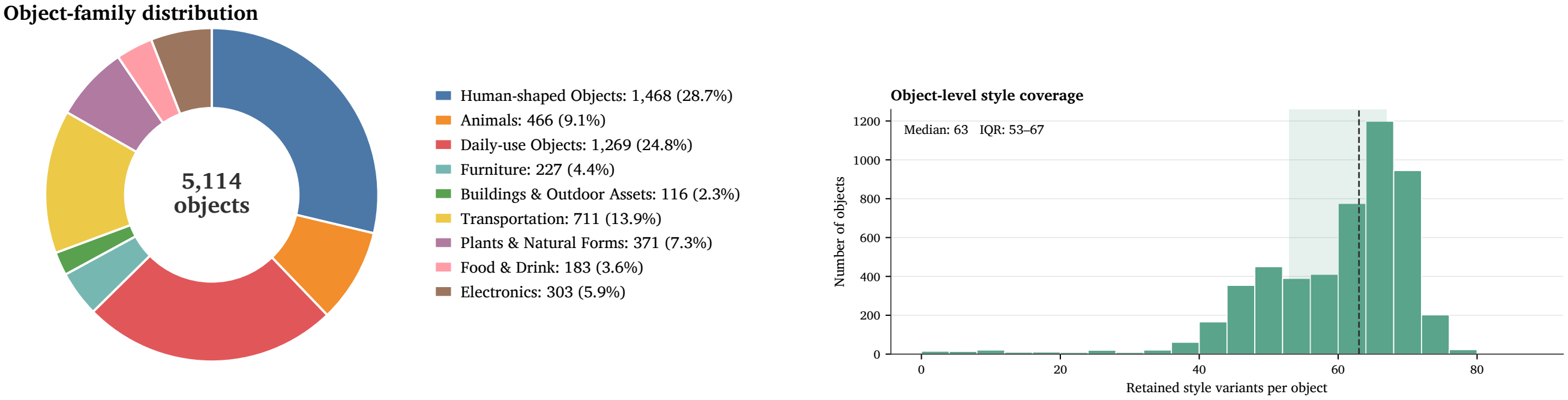



Figure 1: Object coverage in StyleMV-300K. Left: semantic-family distribution over the 5,114 objects. Right: retained style variants per object after filtering.

Please describe the single object in the multi-view image, not a group of four objects, strictly following the format of 3 sentences: The first sentence should describe the overall information using the format A ****; the second sentence should list the components of the object and their spatial relationships; the third sentence should describe the attributes of each component, such as texture, color, and shape.

You can refer to the following example:

Example 1: An antique rotary dial telephone installed on a wooden base. The phone features a handset and a coiled cord, with a circular dial on the front of the base and a small drawer with a handle underneath the dial. The overall appearance of the phone is gold, while the base is a reddish-brown color, and both the dial and the drawer handle are gold.

Example 2: A metallic microscope in black and gold tones. The microscope features a slender cylindrical body with a large round lens on top and a small handle on the side. The base is predominantly black, while the body and lens are more gold in color.

Example 3: A chest with a metal chain and lock. The chest is adorned with metal rivets and a lock, with the chain secured to the top and connected to the lock, and there are metal handles on either side. The wood has a reddish-brown hue, while the metal rivets and lock are black and slightly rusty, and the handles are also dark.

Example 4: A car. The car has a front grille and headlights, featuring a patterned hood. The vehicle has a sedan shape, and the hood pattern is white, resembling a tiger.

(a) Example of detailed caption generation process for each object.

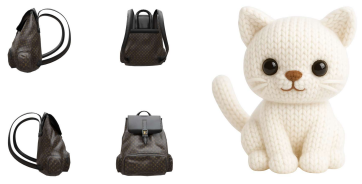

The first image shows a 2*2 grid of canonical multi-views of an object, with a transparent background. The second image serves as a style reference image, specifically {A cat in a white knitted plush style}.

Please generate a new 2*2 grid of canonical four-view images of the object, transferring the style from the reference style image while preserving the original geometry and 3D consistency. The resulting object should not have any shadows, and the background must remain transparent. Migrate only the style, don't also migrate the content of the style image to the resulting image. The final output should be a 1024*1024 pixel image, maintaining the same multi-view layout as the original.

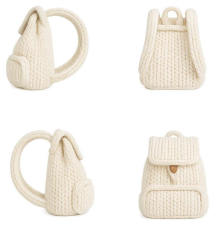

(b) Example of the multi-view image data stylization process.

Figure 2: Example of the StyleMV-300K dataset curation pipeline.

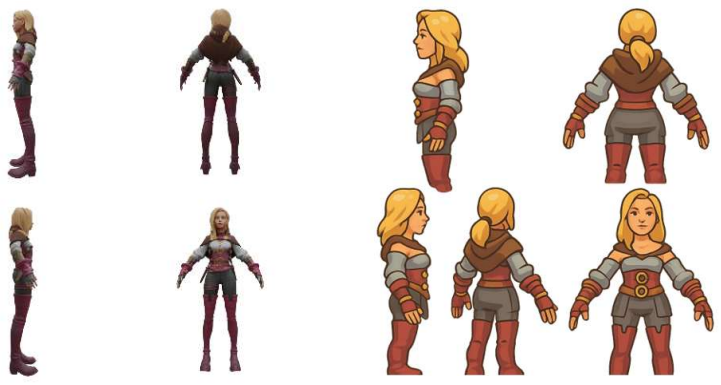

You are a professional 3D content review assistant. There are two images: the first is a standard four-view render, and the second is a stylized version of the first. Determine whether the second image does not conform to a four-view layout.

Identify the viewing angles and their positions (top-left, top-right, bottom-left, bottom-right) in both images. Check if the second image contains exactly four views and if their arrangement matches the first image.

If the second image has a different number of views or the positions are inconsistent with the first image, reply “yes”; otherwise, reply “no”. Your response must be only “yes” or “no”, with no explanation.

(a) Structural Consistency Evaluation

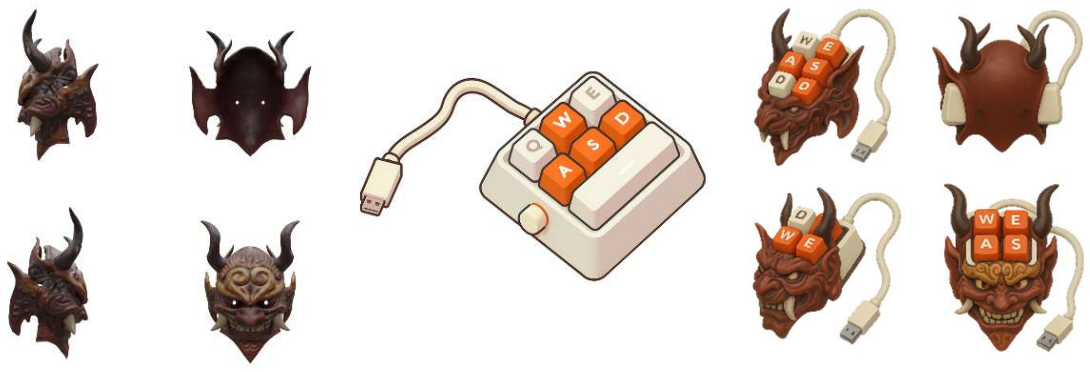



There are three input images. The first image is a rendered quad view image. The second image is a style reference image. It provides stylistic features (e.g., color, texture, and artistic style) but may also contain additional object-related elements (e.g., shapes, structures, or details). The third image is the result of stylizing the first image in the style of the second image.

Please determine if the third image has leaked content. The second image is {a keyboard in the style of cartoon}. Ignoring stylistic elements (e.g., color, texture, art form), carefully compare the shapes and structures of objects between the first image and the third image. If the third image contains any object-related elements (e.g., all or part of the object, shape, structure, or additional details) from the second image that are not present in the first image, it is determined to be a content leak.

If there is a content leak, reply "yes"; otherwise, reply "no." The reply should only be "yes" or "no," without any explanation.

(b) Content Preservation Evaluation

Figure 3: Example of StyleMV-Filter evaluating (a) Structural Alignment and (b) Content Preservation.

# B StyleMV-Bench

**Composition and Coverage.** StyleMV-Bench provides a shared evaluation set for text-guided and image-text-guided stylized multi-view generation. It combines 50 content objects with 60 style-reference images to form 3,000 content–style combinations per task. The content set covers eight semantic families, and the style references span six broad families of artistic appearance. Both tasks use the same object–style pairs, allowing their results to be compared under matched content and style coverage. Each generated output is a $1024 \times 1024$ grid of four $512 \times 512$ canonical views.

Table 4: Composition of StyleMV-Bench. A style-reference image is provided in both tasks.

| Task | Content input | Pairs |
| --- | --- | --- |
| Text-guided | Caption | $50 \times 60 = 3{,}000$ |
| Image-text-guided | Image + caption | $50 \times 60 = 3{,}000$ |

**Reference Selection.** All benchmark content objects and style-reference images are excluded from training. The 60 style references cover both new exemplars of represented fine-grained styles and additional fine-grained styles beyond the training taxonomy.

**Task Inputs and Output Contract.** In the text-guided task, a method receives an object caption and a style-reference image. In the image-text-guided task, it additionally receives a content-reference image of the object. Both tasks require exactly four canonical views—front, back, left, and right—arranged in a $2 \times 2$ grid. The same captions and reference images are shared across methods. For GPT-Image, we use a fixed baseline prompt that explicitly specifies the required views, object consistency across views, consistent application of the reference appearance, a clean white background, and the absence of extra objects or labels. Its layout is fixed to front/left/back/right in the top-left/top-right/bottom-left/bottom-right panels to reduce prompt ambiguity. View completeness in the user study is judged by the presence of the four required viewpoints regardless of their panel order.

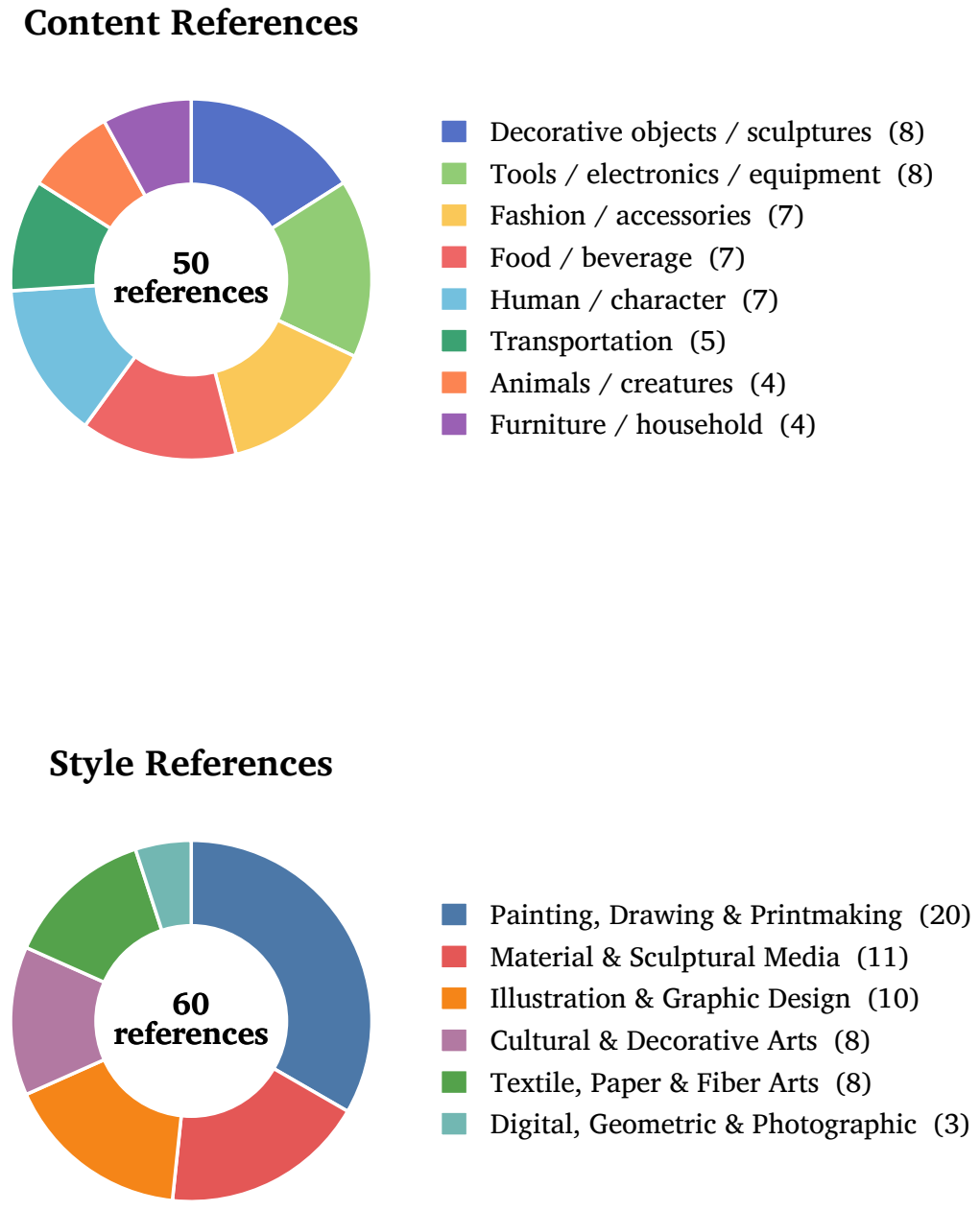


Figure 4: Coverage of StyleMV-Bench across eight content families and six broad families of artistic appearance.

**GPT-Image Prompt.** The text-guided template identifies the input as the style-reference image and inserts the object caption into the multi-view instruction. The image-text-guided template identifies the first input as the object reference and the second as the style reference, and additionally asks the model to preserve the object’s identity and shape. Their shared instruction is:

> Generate exactly four canonical views of the object: front, back, left, and right. Arrange them in a $2 \times 2$ grid; preserve consistent geometry, proportions, structure, and identifying details across views; apply the visual appearance of the style reference consistently without copying its subject or composition; keep the complete object centered at a similar scale on a clean opaque white background; and do not add text, labels, borders, shadows, or extra objects.

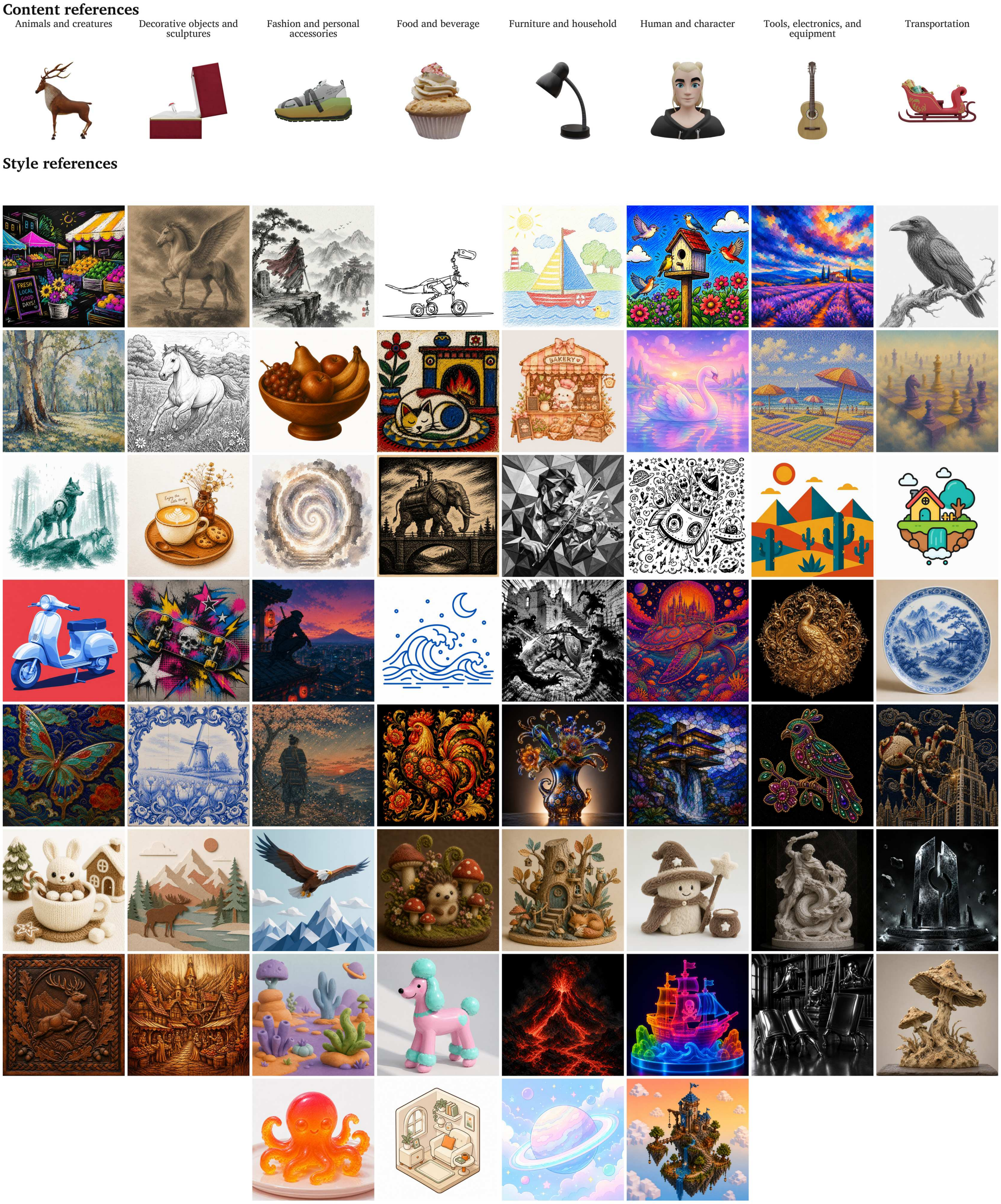


Figure 5: Content references and all 60 style-reference images used in StyleMV-Bench.

# C Additional Experiments

**Analysis of Perceptual Supervision.** We reuse the corresponding raw multi-view images as DINOv3-based perceptual anchors during training, complementing the flow-matching objective with structural guidance. The final training objective combines the flow-matching loss and the perceptual loss:

$$\mathcal{L} = \mathcal{L}_{FM} + \lambda \mathcal{L}_{\text{perc}},$$

where $\lambda$ is a weighting factor that balances the perceptual supervision and the flow-matching objective. We observe in our experiments that overly large values of $\lambda$ can lead to degraded generation quality, as illustrated in Figure 6. In practice, we set $\lambda = 0.2$ to achieve a good balance.

**User Study.** We conducted a user study to evaluate our method on both text-guided and image-text-guided stylized multi-view image generation tasks. Before the user study, participants received standardized instructions on the four evaluation criteria. In each trial, the target style exemplar was displayed alongside the generated results to facilitate direct comparison of style consistency. For each case, participants produced one overall ranking of the four methods by jointly considering four questions:

1. **Completeness of Views**. Is the result **a complete** $2 \times 2$ **layout** with all four viewpoints **(front, back, left, and right)**? The output must contain exactly these viewpoints, while their order can be arbitrary.
2. **Viewpoint Consistency**. How well do the constituent views appear to be 3D consistent with each other?
3. **Content Relevance**. How well does the output **fit** the semantic content of the given prompt (and content reference image)?
4. **Style Consistency**. How well does the output **fit** the visual style of the reference style image?

All options were displayed in a random sequence, with participants allowed to magnify them for detailed inspection. We distributed questionnaires to 32 participants, consisting of students and researchers from the fields of Computer Science, Electrical Engineering, and Mathematics. Each participant evaluated 20 content–style cases per generation task and ranked the outputs of four methods for each case, yielding 80 method-level rank assignments per participant and 2,560 rank assignments per task in total ($32 \times 20 \times 4$). As shown in Figure 8, we provide a screenshot of the questions used in our user study.

**Additional Qualitative Comparisons.** We provide additional qualitative comparisons for text-guided and image-text-guided stylized multi-view generation in Figures 10 and 11.

**Additional Style Gallery.** To further illustrate StyleMV's coverage across diverse artistic appearances, Figures 12 and 13 present additional image-text-guided results spanning varied content and style references.

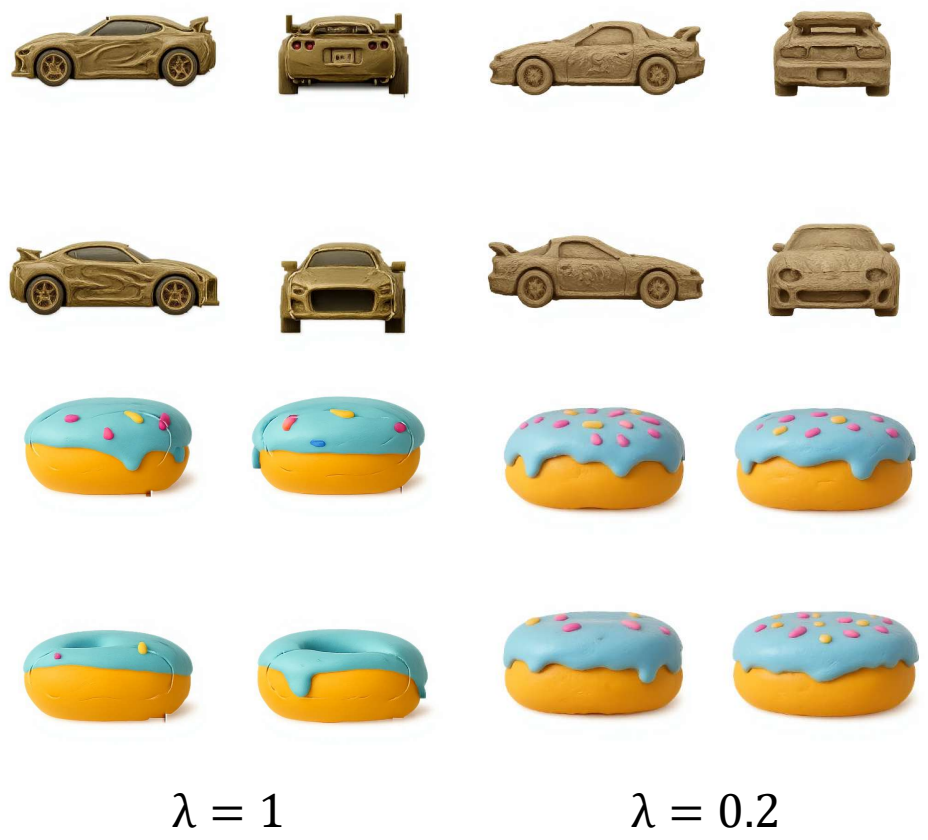


Figure 6: Overly large values of the perceptual-supervision weight $\lambda$ lead to degraded generation quality.

**Application: Stylized 3D Generation.** Stylized multi-view images can facilitate downstream 3D generation. As illustrated in Figure 9, Tripo AI reconstructs 3D assets from generated stylized multi-view images while preserving their artistic appearance.

**Scaling to Denser View Configurations.** StyleMV extends canonical four-view generation to denser camera coverage without changing its learned $2 \times 2$ output unit. Each group contains four azimuths separated by $90^\circ$ and is indexed by the elevation and azimuth of its top-left view. We inject the target camera explicitly through the text condition, using prompts such as `elev=0, azi=45`. The anchor group is generated from the style and content references; the azimuth-offset group then uses the anchor as its reference, while each elevated group uses the corresponding low-elevation group. Repeating this camera-conditioned expansion supports denser-view data construction and model adaptation. We validate it at 16 views in Figure 7, covering eight azimuths at each of two elevations, and the same formulation can be extended to 32 or 64 views.

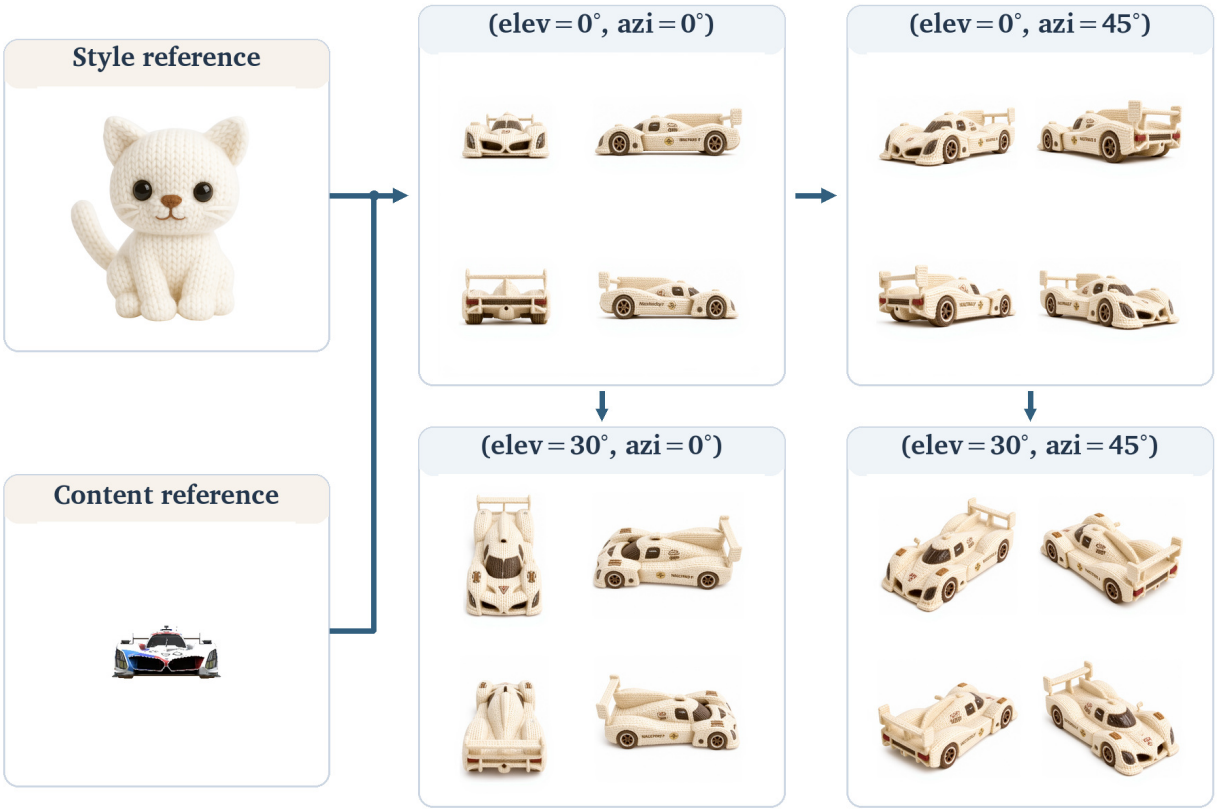


Figure 7: Validation of the denser-view generation paradigm at 16 views. Four camera-conditioned $2 \times 2$ groups cover eight azimuths at two elevations.

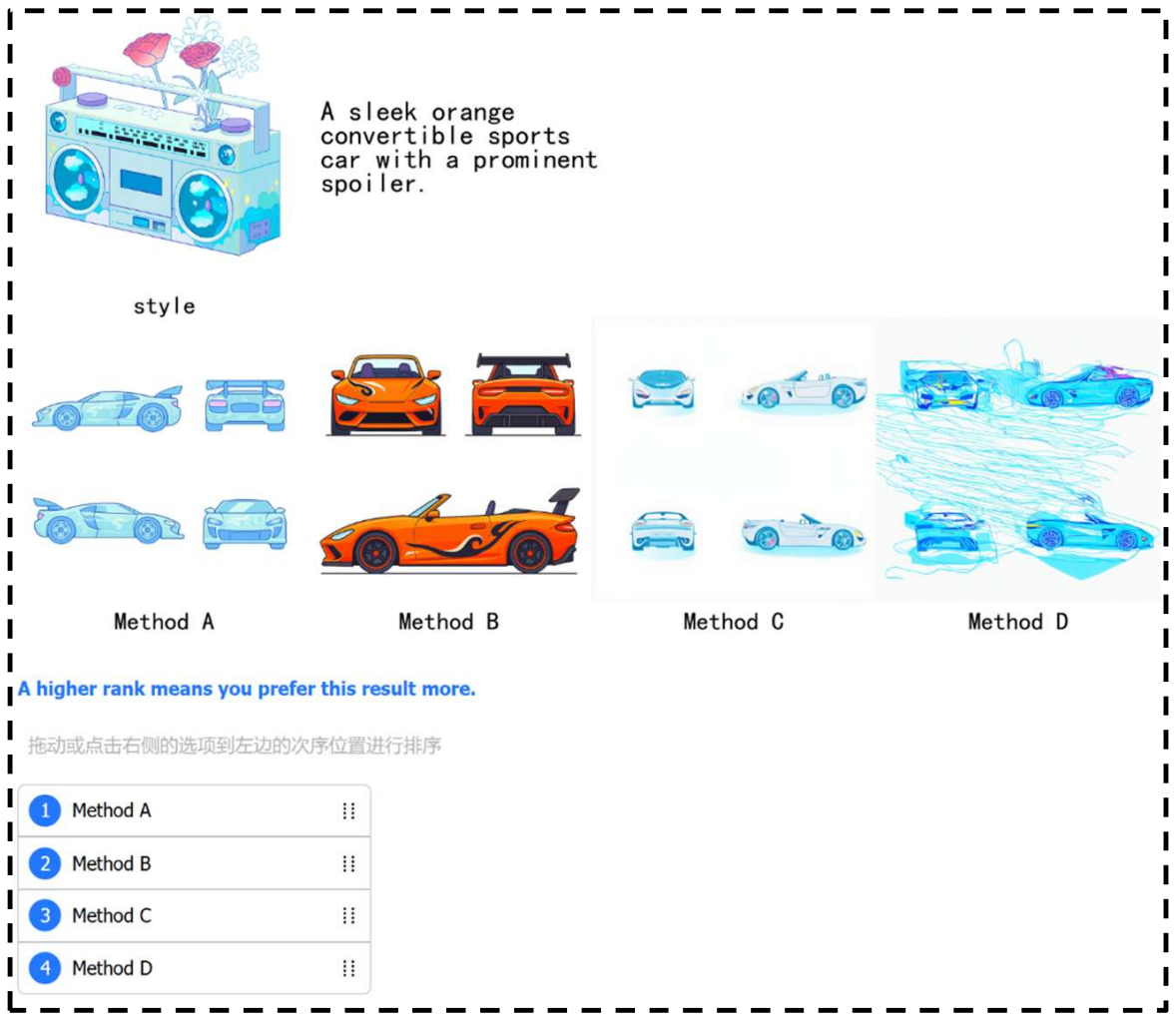


(a) Text-guided Stylized Multi-view Image Generation Survey

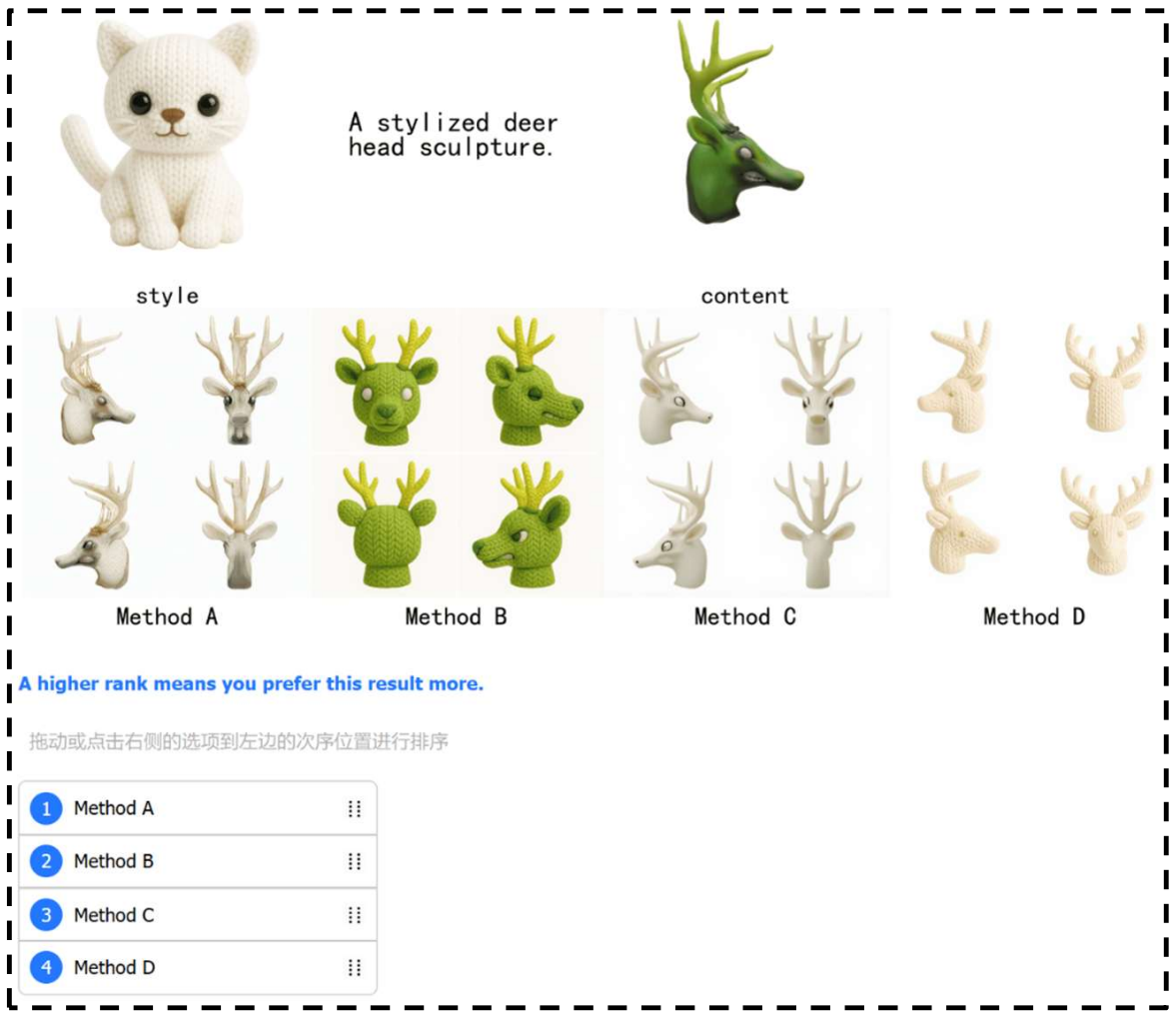


(b) Image-Text-guided Stylized Multi-view Image Generation Survey

Figure 8: Screenshot of questions used in our user study.

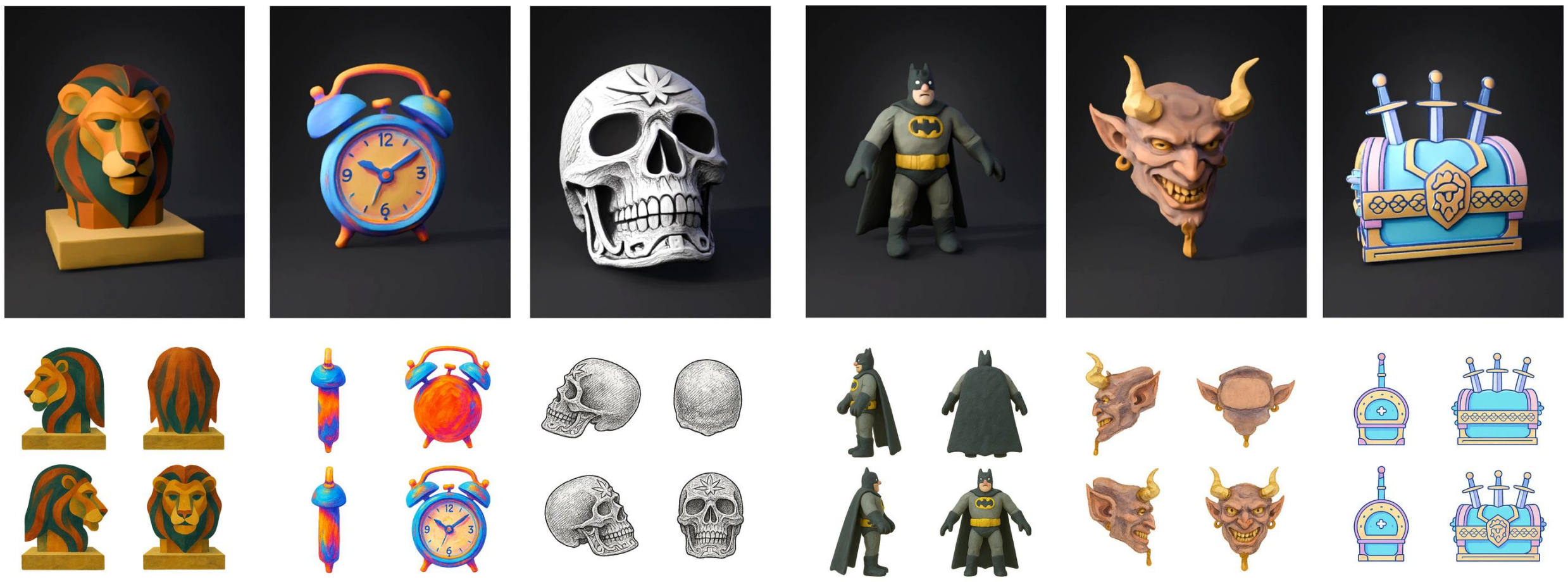


Figure 9: Stylized multi-view images enabling downstream stylized 3D asset generation.

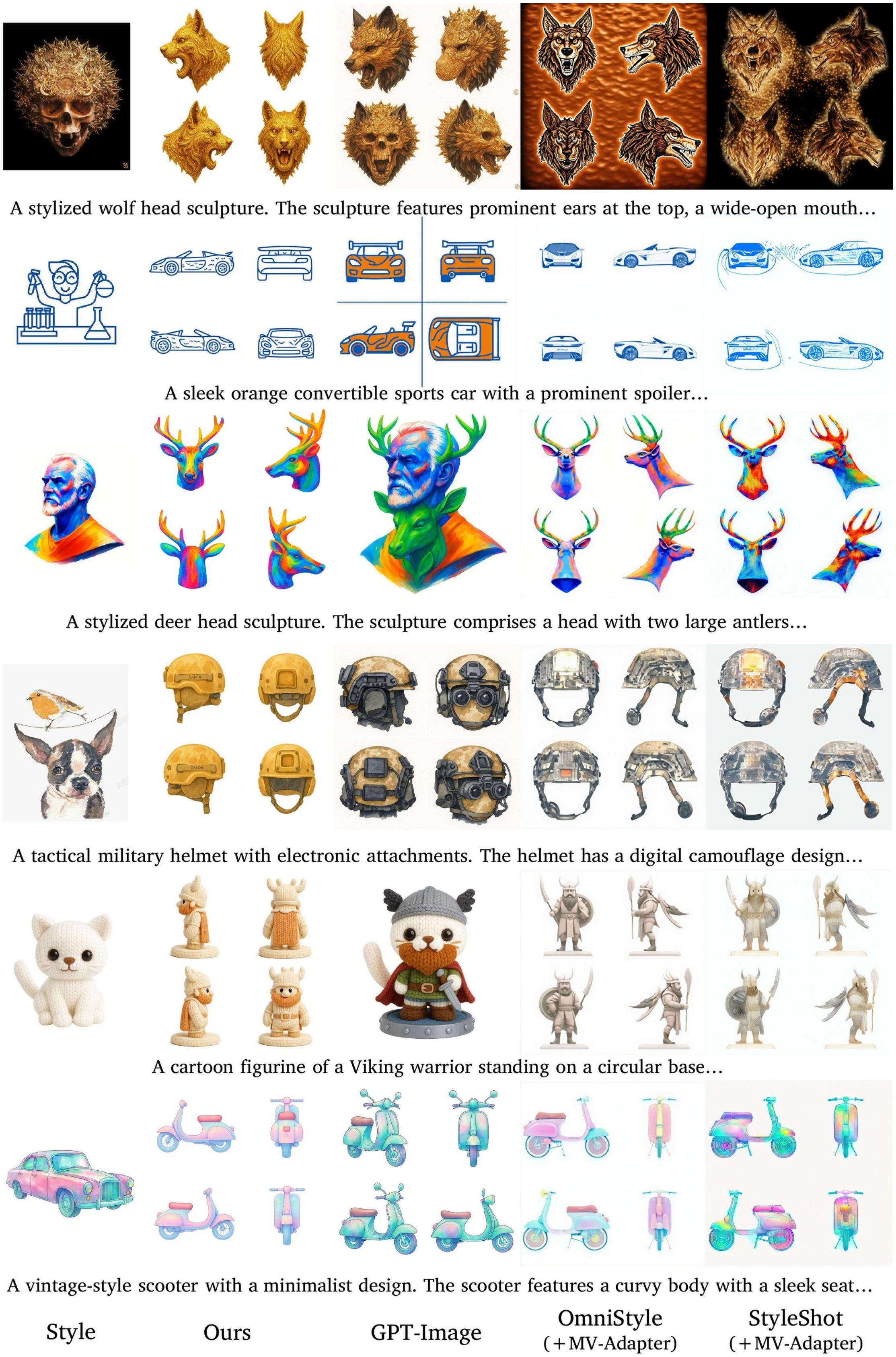



Figure 10: Additional qualitative comparisons of text-guided stylized multi-view generation.

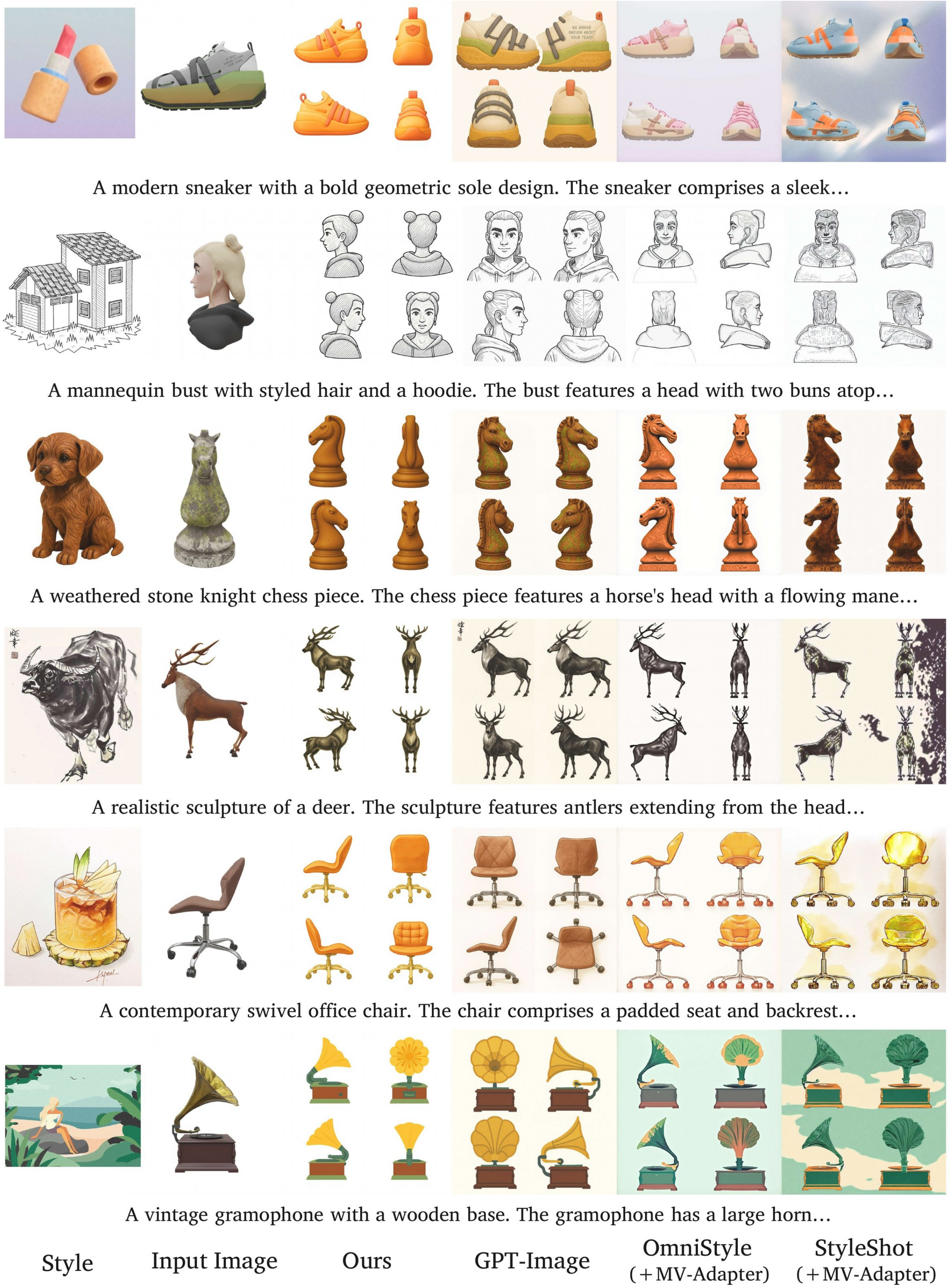


Figure 11: Additional qualitative comparisons of image-text-guided stylized multi-view generation.

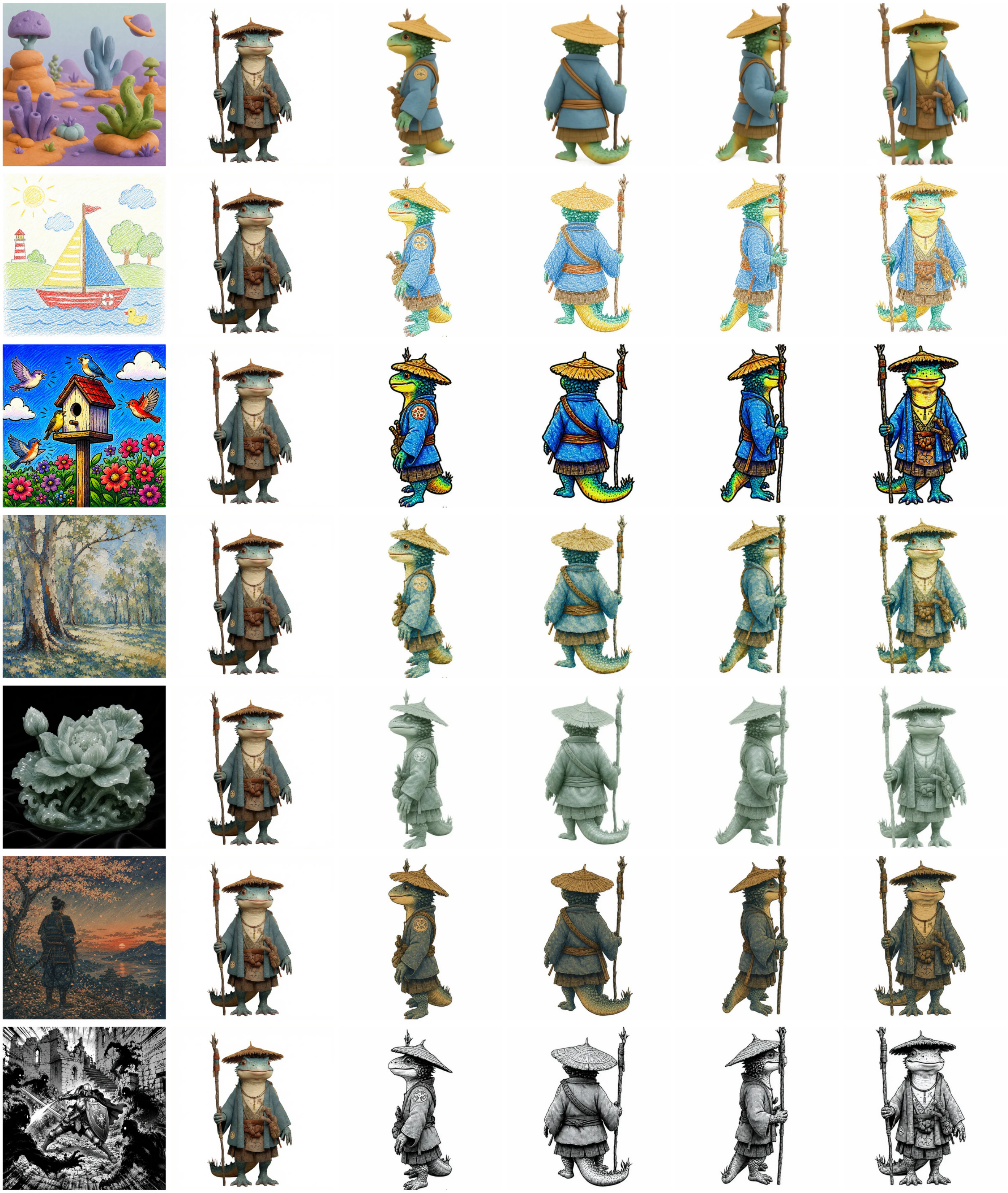

Figure 12: Additional StyleMV results across diverse artistic styles. From left to right, each example presents the style reference, content reference, and generated multi-view images. Text prompt: *An anthropomorphic lizard stands upright and holds a wooden staff while dressed in traditional attire. Its blue-green scaly skin contrasts with a straw hat, a blue robe tied with a brown sash, and small accessories like a pouch.*

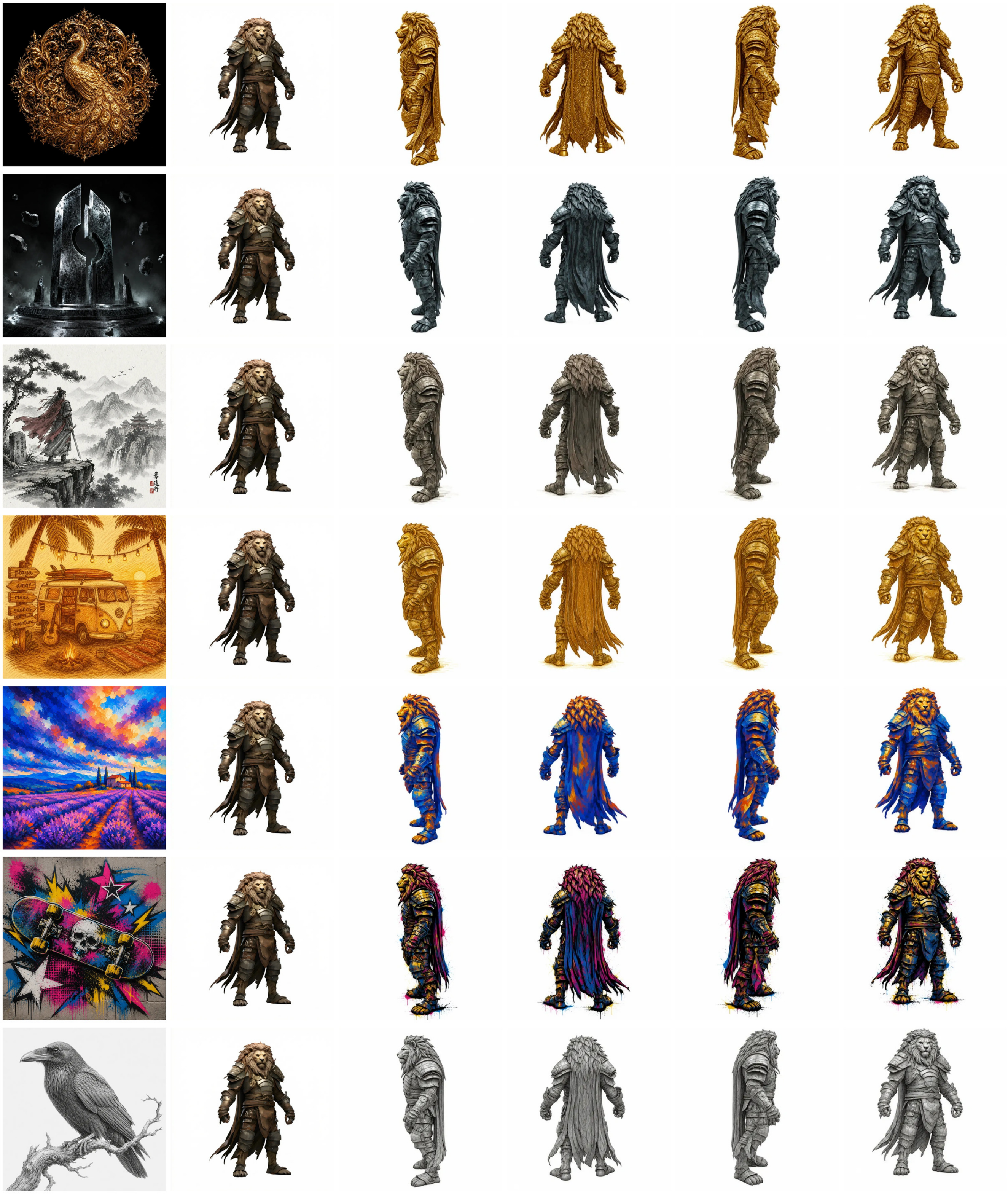



Figure 13: Additional StyleMV results across diverse artistic styles. From left to right, each example presents the style reference, content reference, and generated multi-view images. Text prompt: *A humanoid lion stands upright in a commanding pose. Its detailed armor combines metallic and leather components, complemented by a flowing mane and a fierce expression.*

# Media Supplement

# StyleMV: Towards High-Quality Stylized Multi-View Image Generation

This media supplement presents 126 additional StyleMV results across the two generation tasks evaluated in the paper. The collection is organized to expose the breadth of content and artistic appearances while retaining the same presentation protocol throughout. Image-text-guided results are shown first, followed by text-guided results.

## A Organization

The supplement contains 63 image-text-guided examples on Pages 2–10 and 63 text-guided examples on Pages 11–19. Each gallery page contains seven examples, with one example per row. For image-text-guided generation, a row presents the style reference, content reference, and generated multi-view result. For text-guided generation, a row presents the style reference and generated multi-view result.

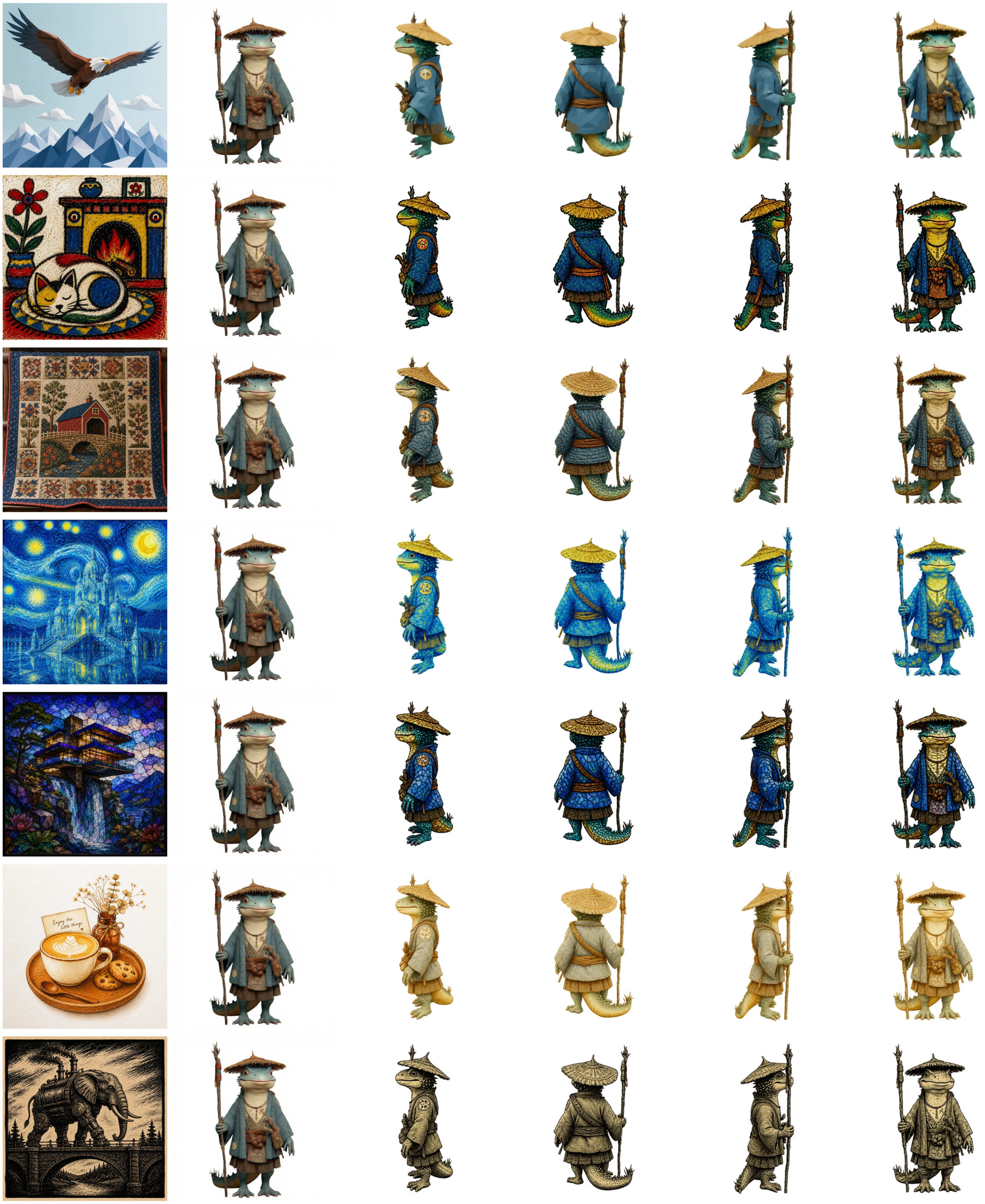


Figure 1: Additional image-text-guided StyleMV results (1/9). Each row presents the style reference, content reference, and generated multi-view result as separate view panels. Text prompt: *An anthropomorphic lizard stands upright and holds a wooden staff while dressed in traditional attire. Its blue-green scaly skin contrasts with a straw hat, a blue robe tied with a brown sash, and small accessories like a pouch.*

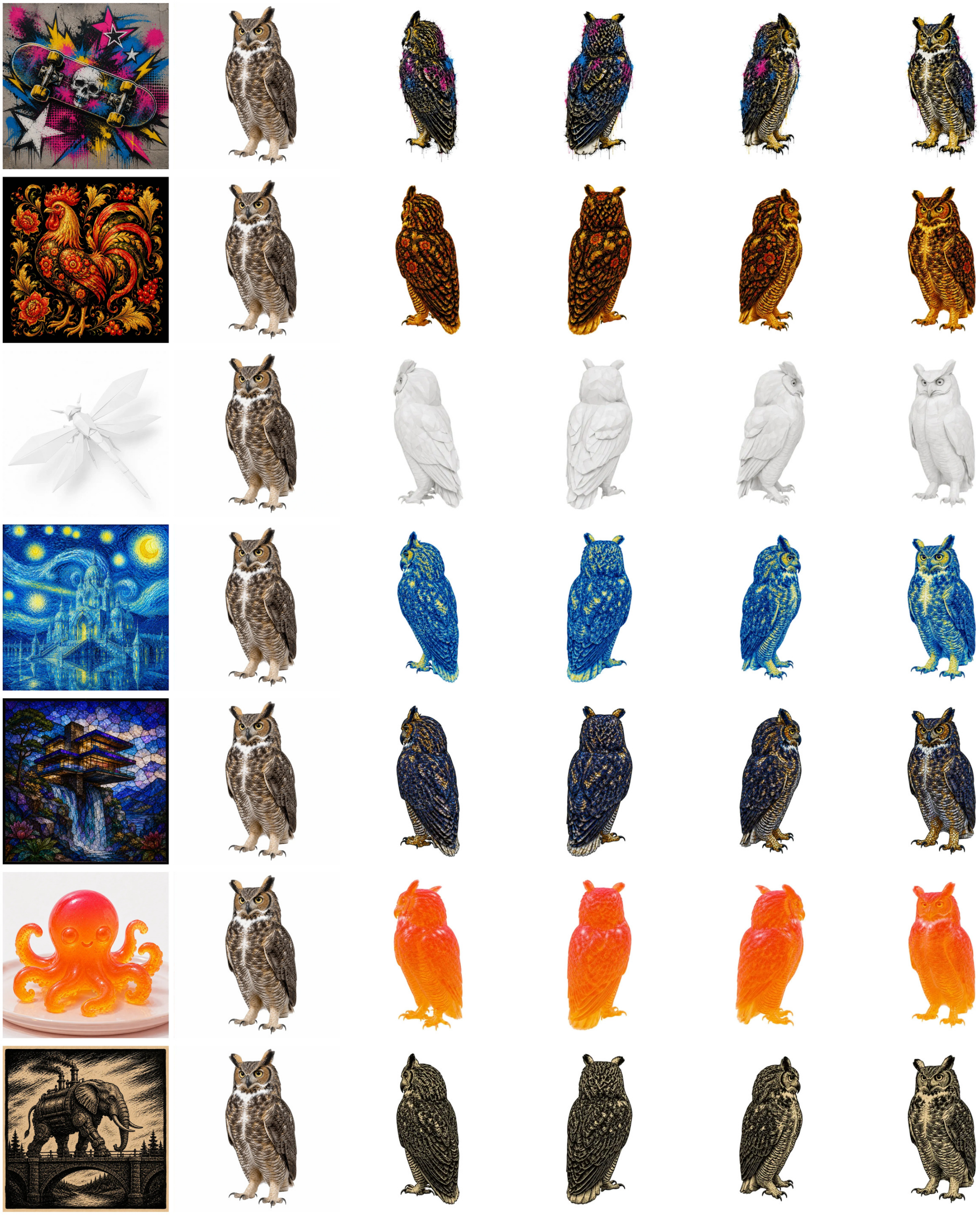

Figure 2: Additional image-text-guided StyleMV results (2/9). Each row presents the style reference, content reference, and generated multi-view result as separate view panels. Text prompt: *A great horned owl.*

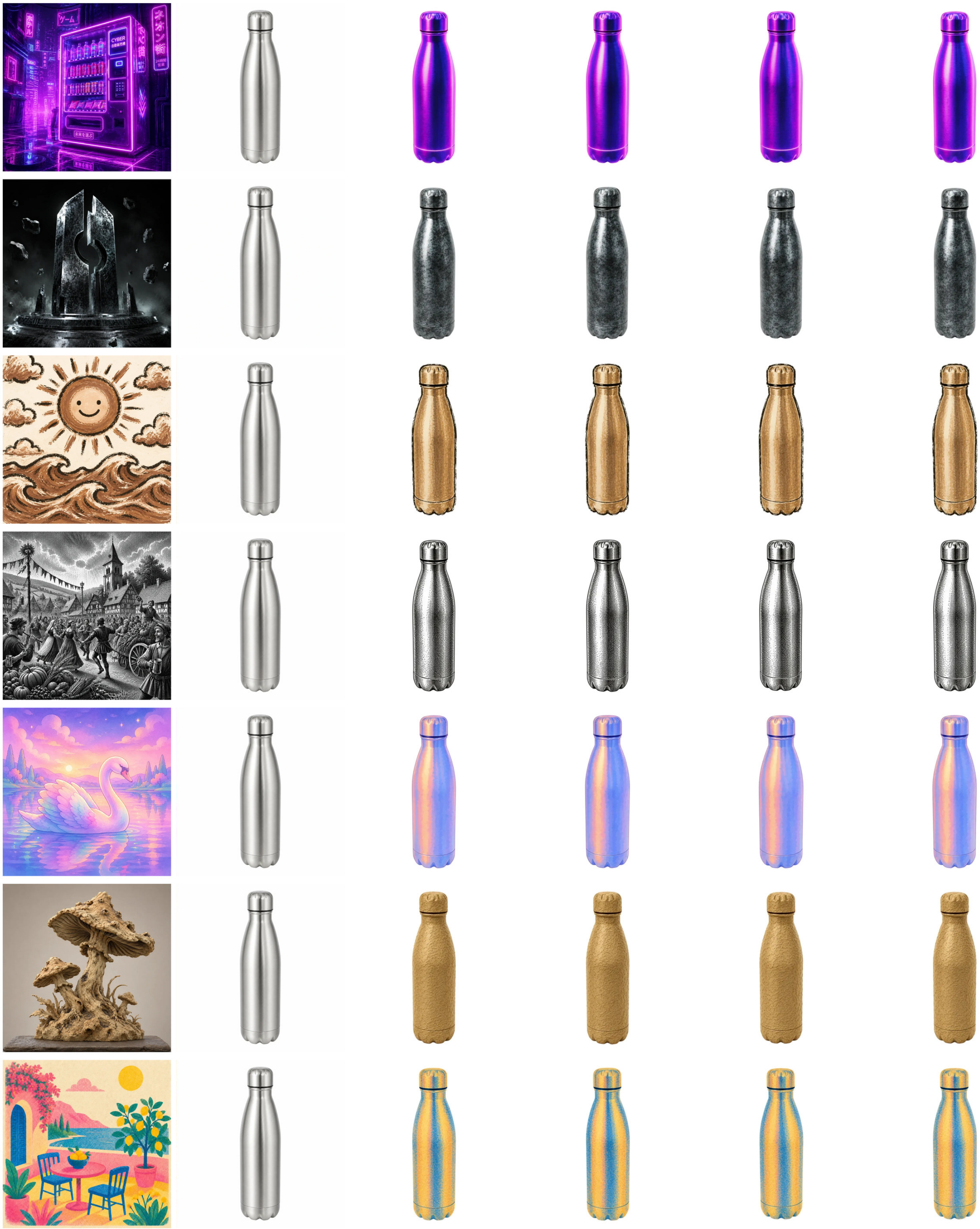


Figure 3: Additional image-text-guided StyleMV results (3/9). Each row presents the style reference, content reference, and generated multi-view result as separate view panels. Text prompt: *A metal water bottle*.

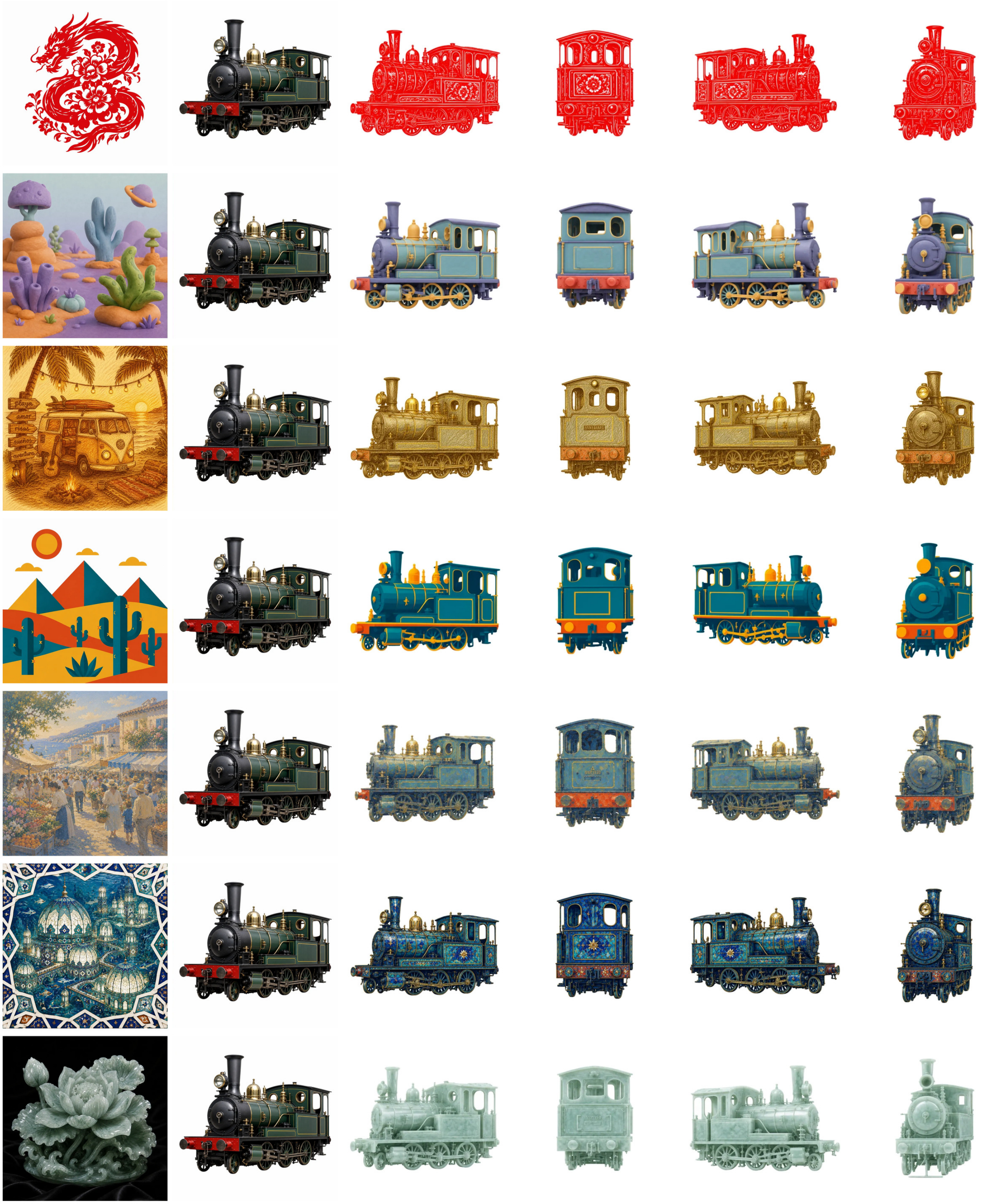


Figure 4: Additional image-text-guided StyleMV results (4/9). Each row presents the style reference, content reference, and generated multi-view result as separate view panels. Text prompt: *A steam locomotive*.

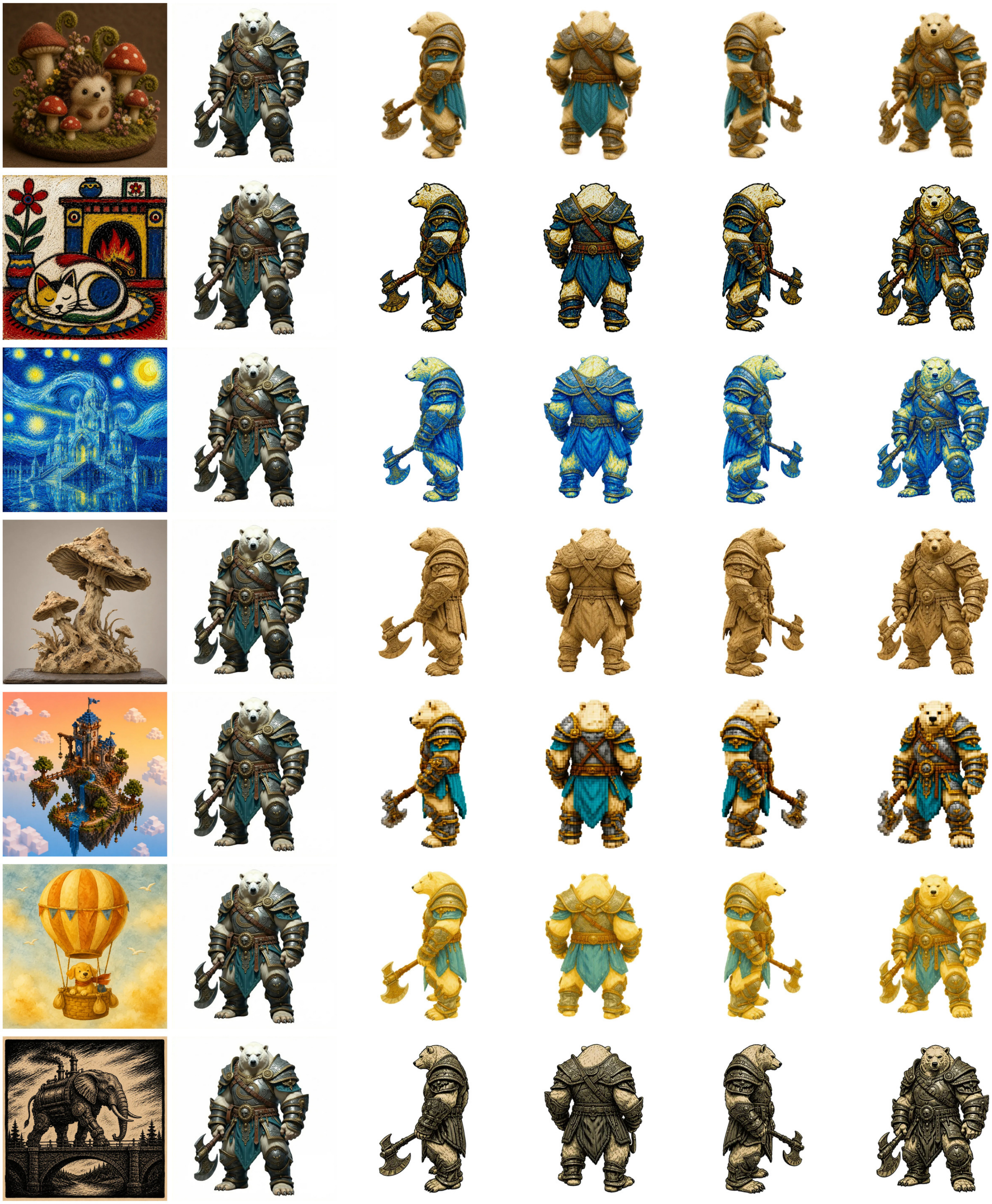

Figure 5: Additional image-text-guided StyleMV results (5/9). Each row presents the style reference, content reference, and generated multi-view result as separate view panels. Text prompt: *A humanoid polar bear stands upright holding a large ornate axe. Its intricate silver and gold armor features teal fabric accents, detailed engravings, leather straps, and decorative embellishments.*

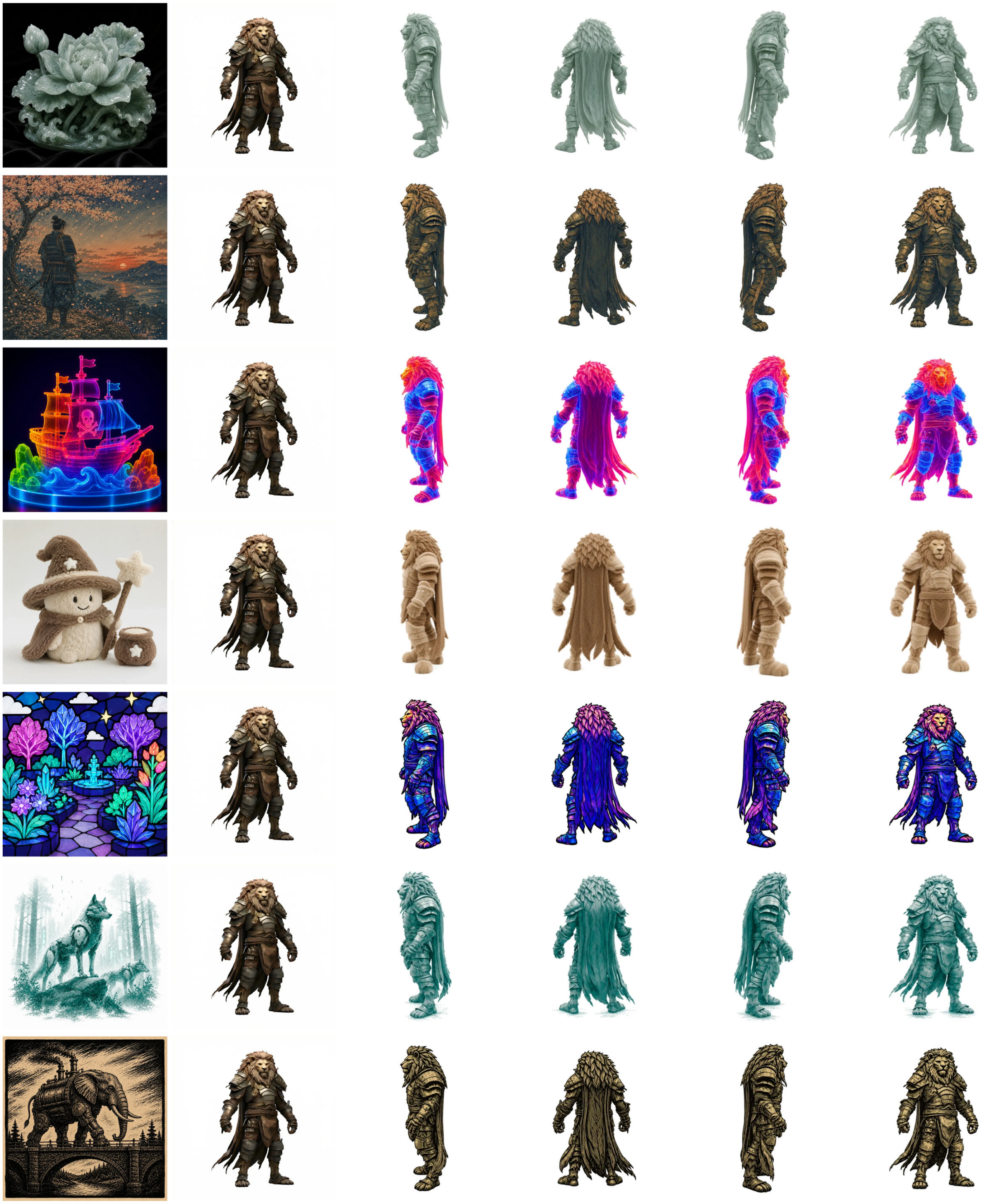

Figure 6: Additional image-text-guided StyleMV results (6/9). Each row presents the style reference, content reference, and generated multi-view result as separate view panels. Text prompt: *A humanoid lion stands upright in a commanding pose. Its detailed armor combines metallic and leather components, complemented by a flowing mane and a fierce expression.*

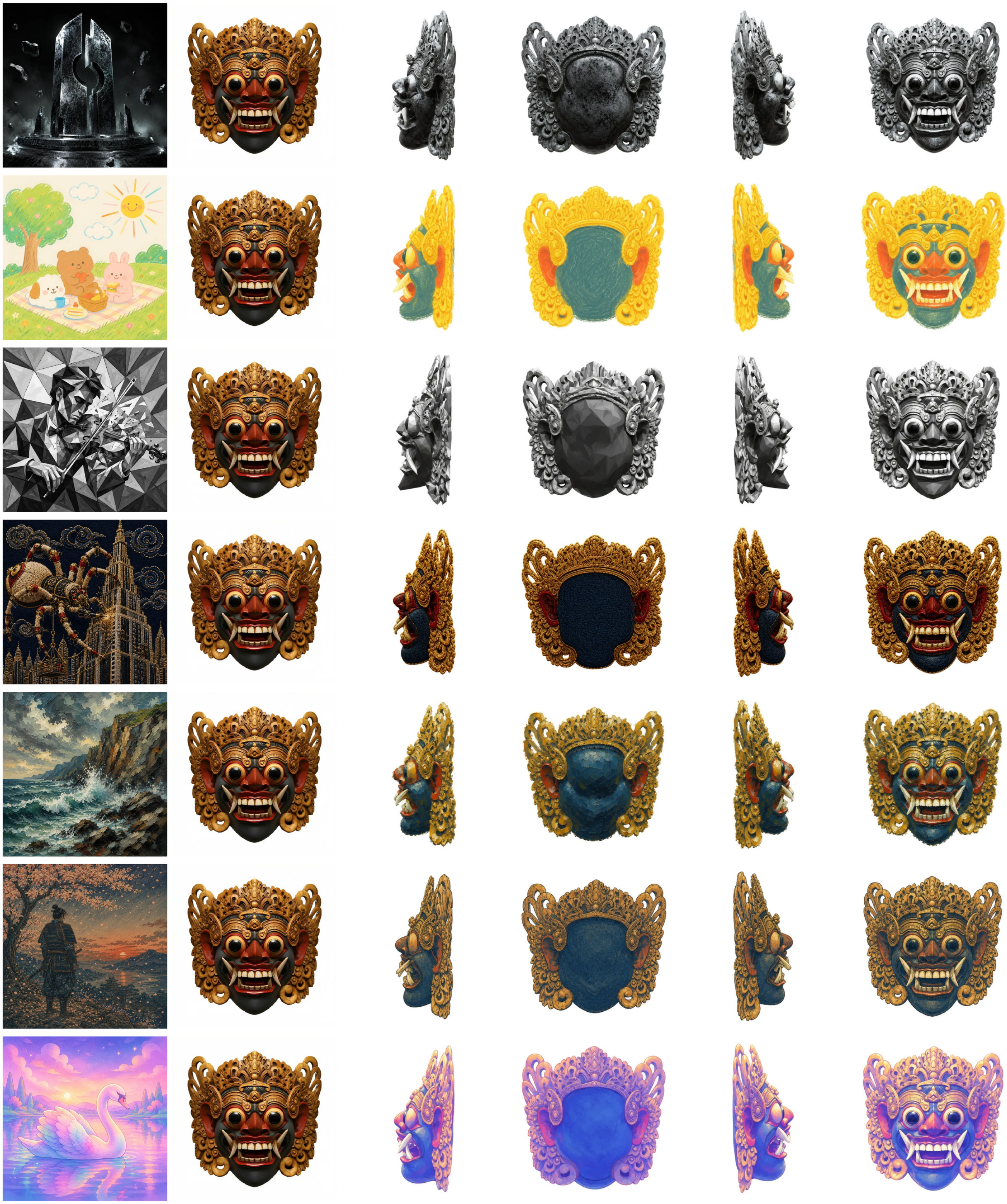

Figure 7: Additional image-text-guided StyleMV results (7/9). Each row presents the style reference, content reference, and generated multi-view result as separate view panels. Text prompt: *A traditional Balinese mask displays a fierce expression with ornate craftsmanship. Its dark face includes large round eyes, sharp white fangs, and intricate golden carvings forming elaborate head patterns.*

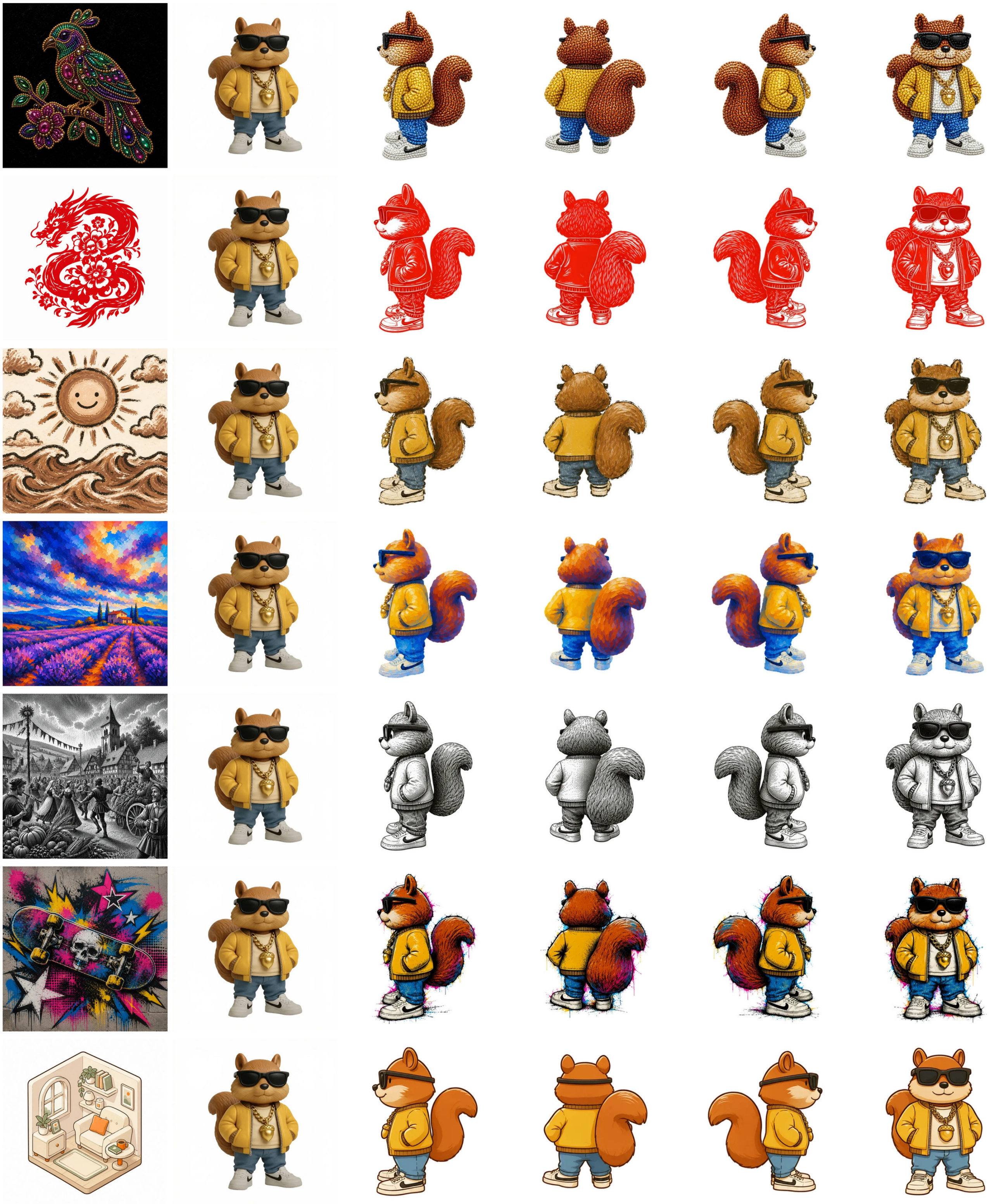

Figure 8: Additional image-text-guided StyleMV results (8/9). Each row presents the style reference, content reference, and generated multi-view result as separate view panels. Text prompt: *A cartoonish squirrel stands upright with its hands in the pockets of its jacket. It has brown fur, a yellow jacket, blue jeans, white sneakers, black sunglasses, and a gold acorn-shaped necklace.*

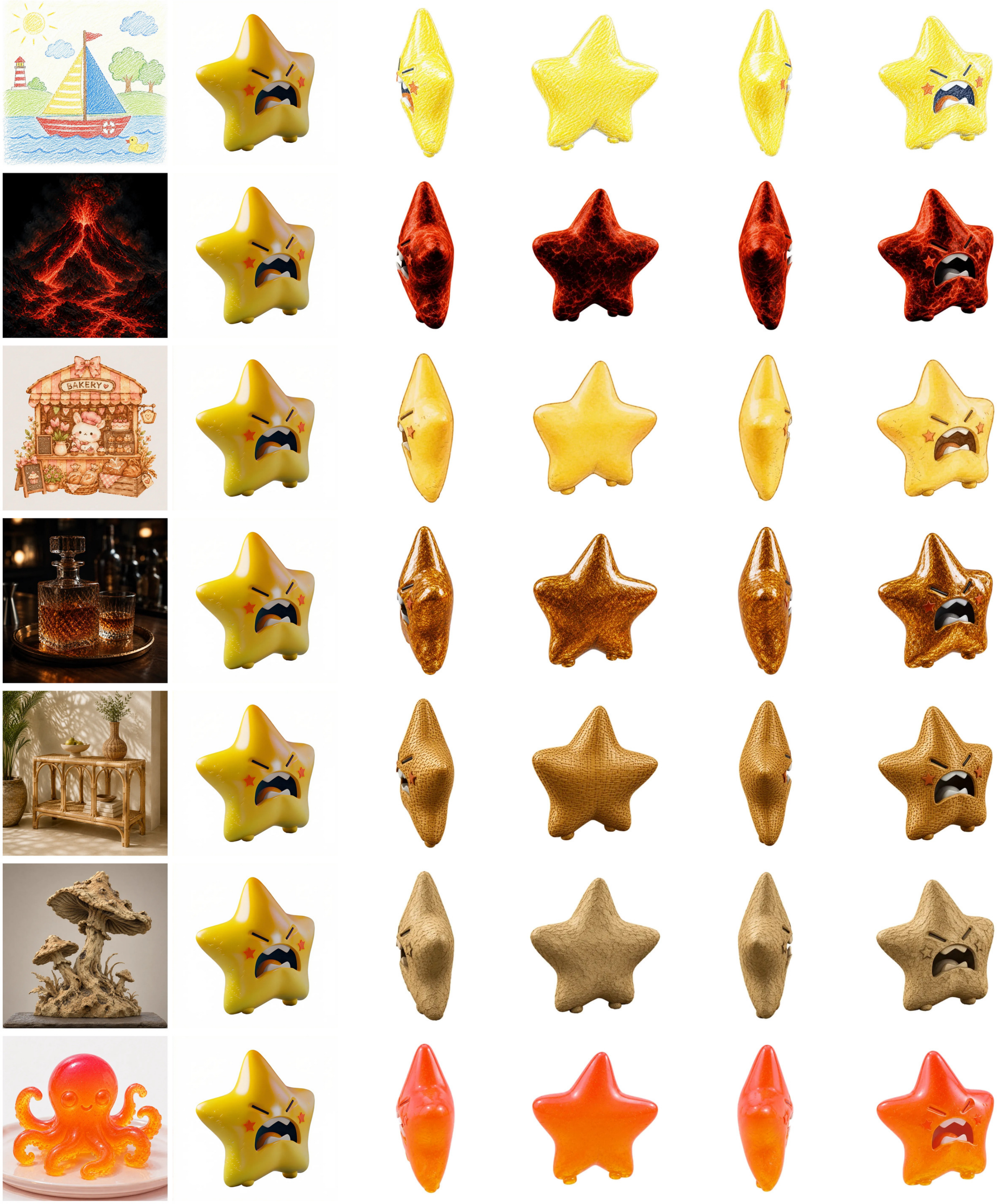


Figure 9: Additional image-text-guided StyleMV results (9/9). Each row presents the style reference, content reference, and generated multi-view result as separate view panels. Text prompt: *A stylized star-shaped character strikes a dynamic, expressive pose. It is bright yellow with orange star-shaped cheeks, a wide open mouth revealing teeth, and small rounded feet.*

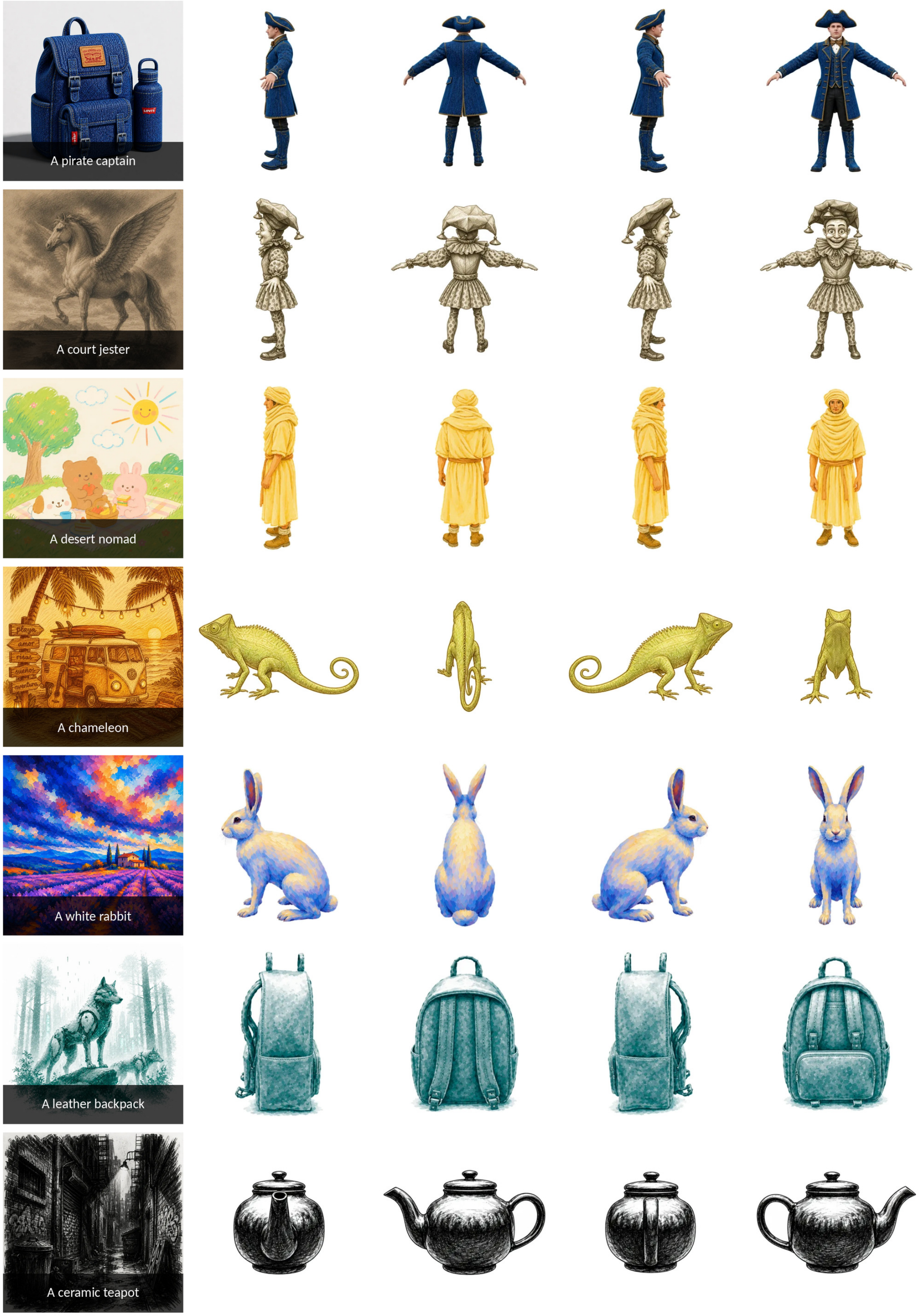



Figure 10: Additional text-guided StyleMV results (1/9). Each row presents the style reference with its text prompt and the generated multi-view result as separate view panels.

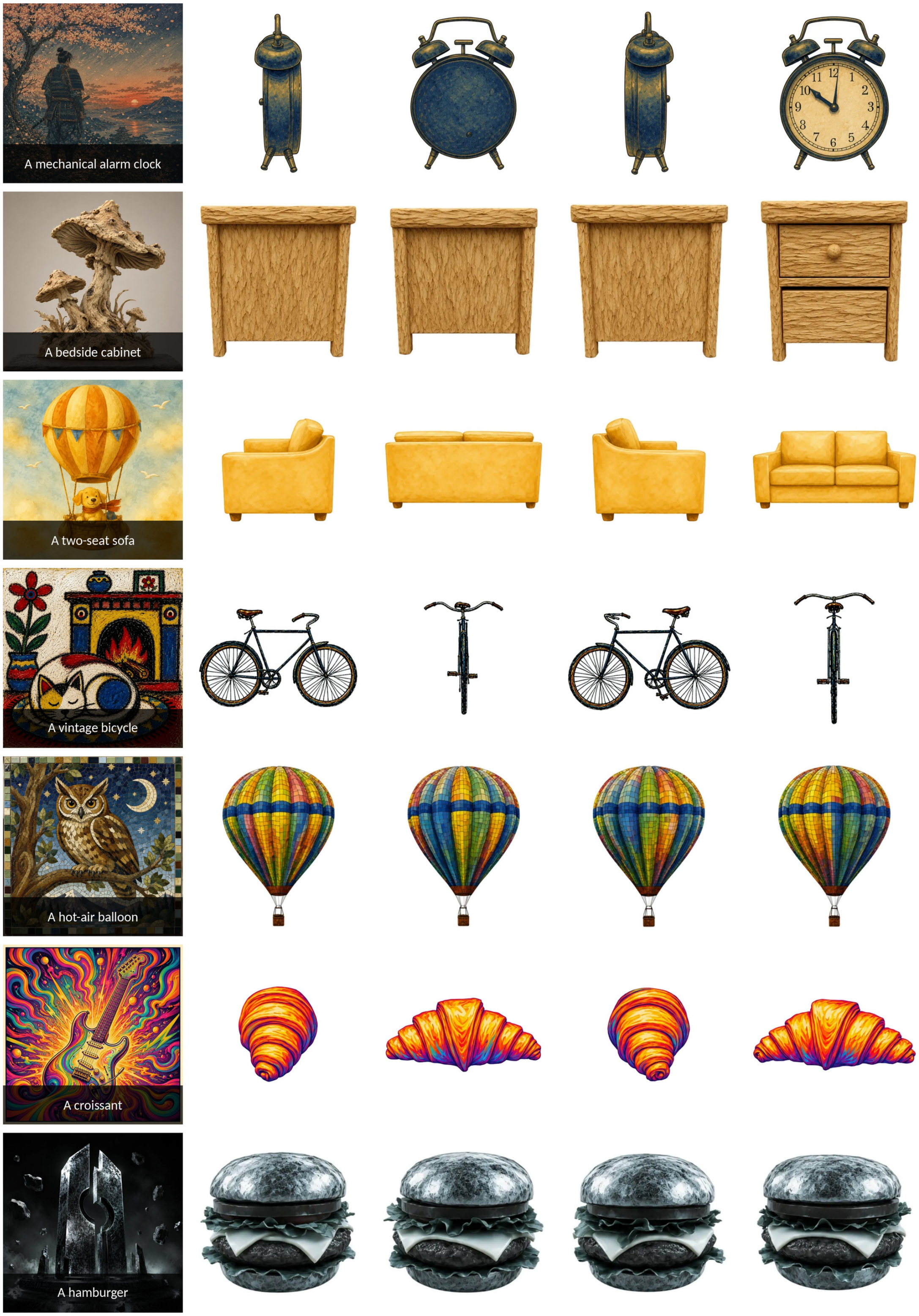


Figure 11: Additional text-guided StyleMV results (2/9). Each row presents the style reference with its text prompt and the generated multi-view result as separate view panels.

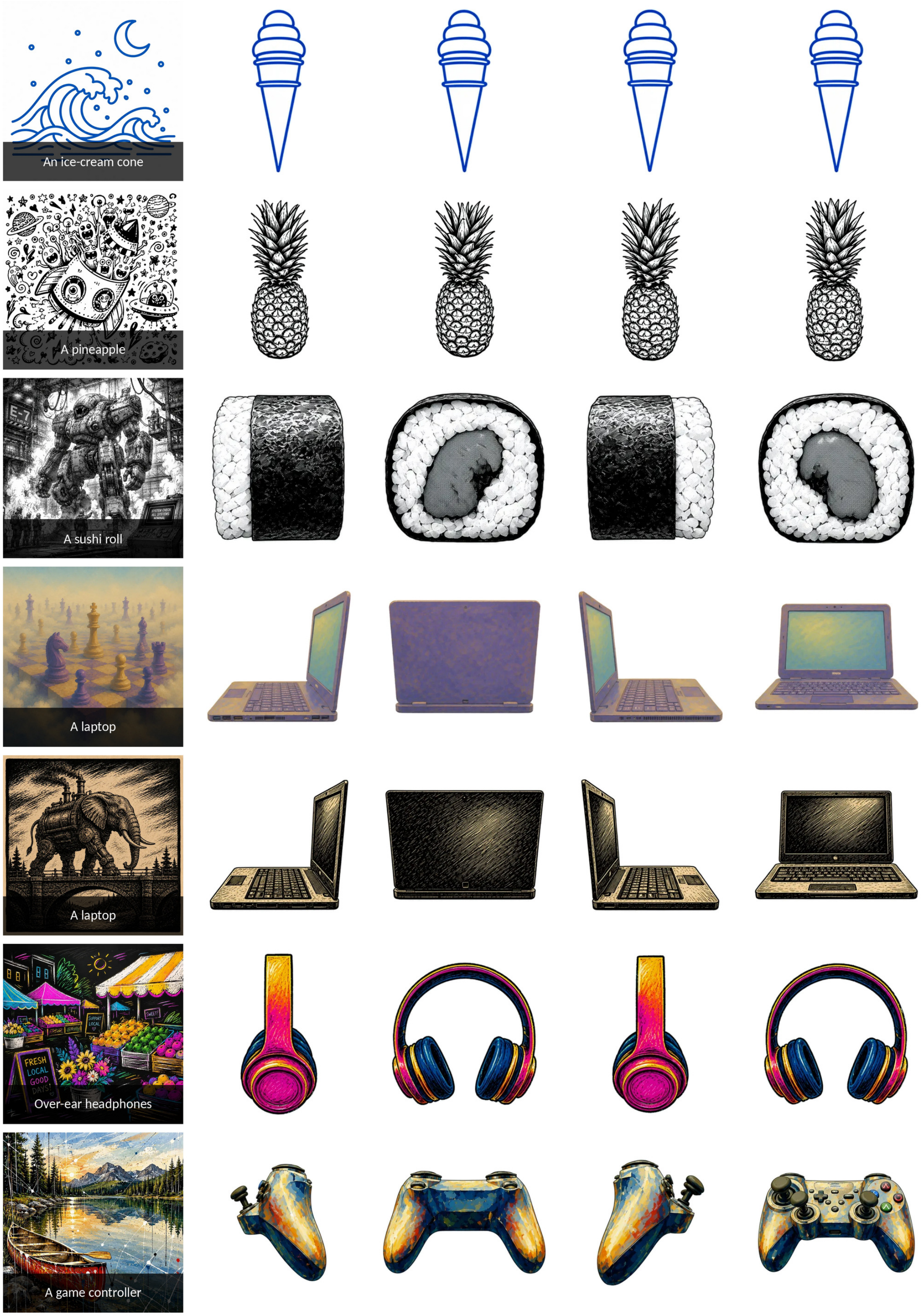


Figure 12: Additional text-guided StyleMV results (3/9). Each row presents the style reference with its text prompt and the generated multi-view result as separate view panels.

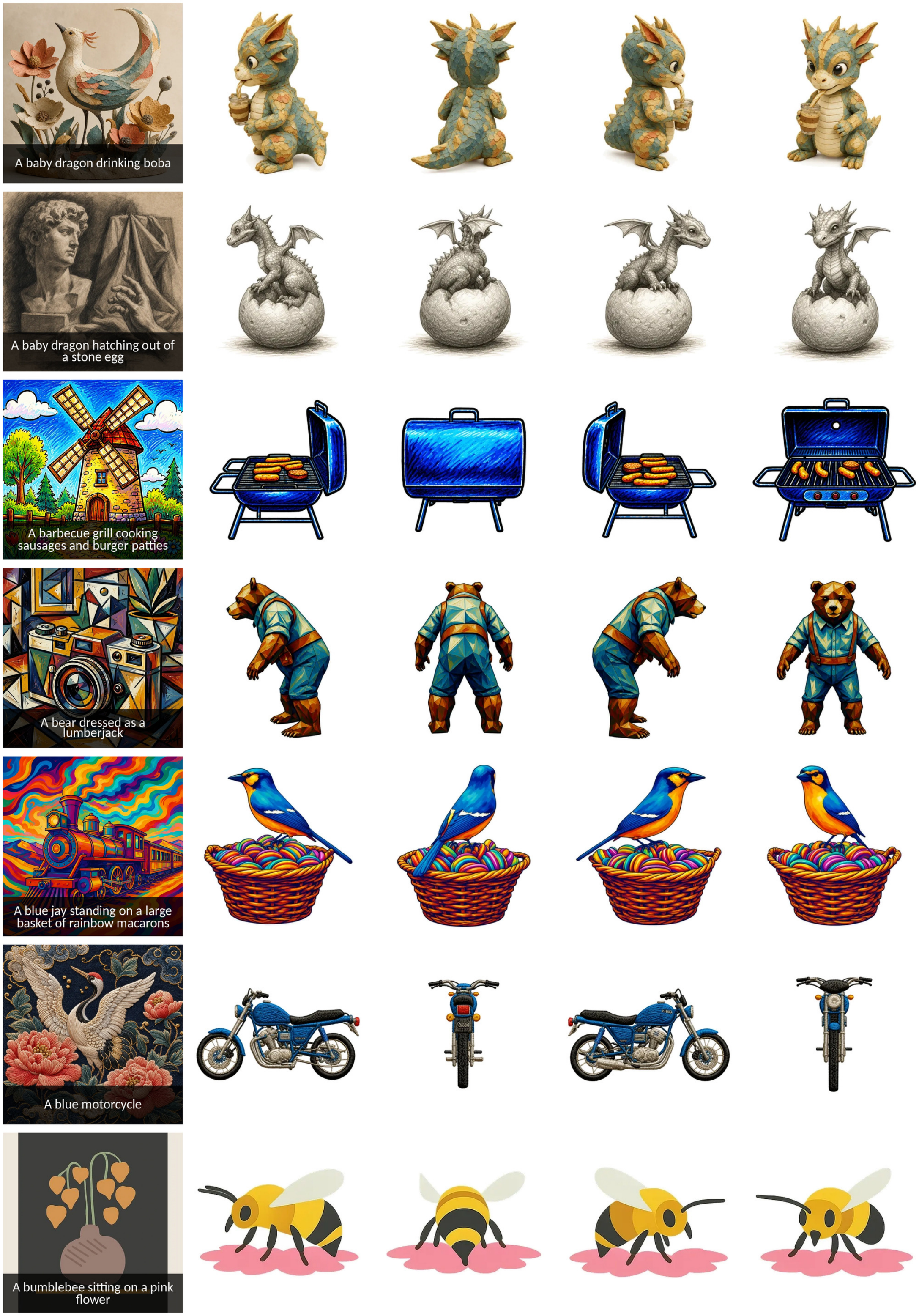


Figure 13: Additional text-guided StyleMV results (4/9). Each row presents the style reference with its text prompt and the generated multi-view result as separate view panels.

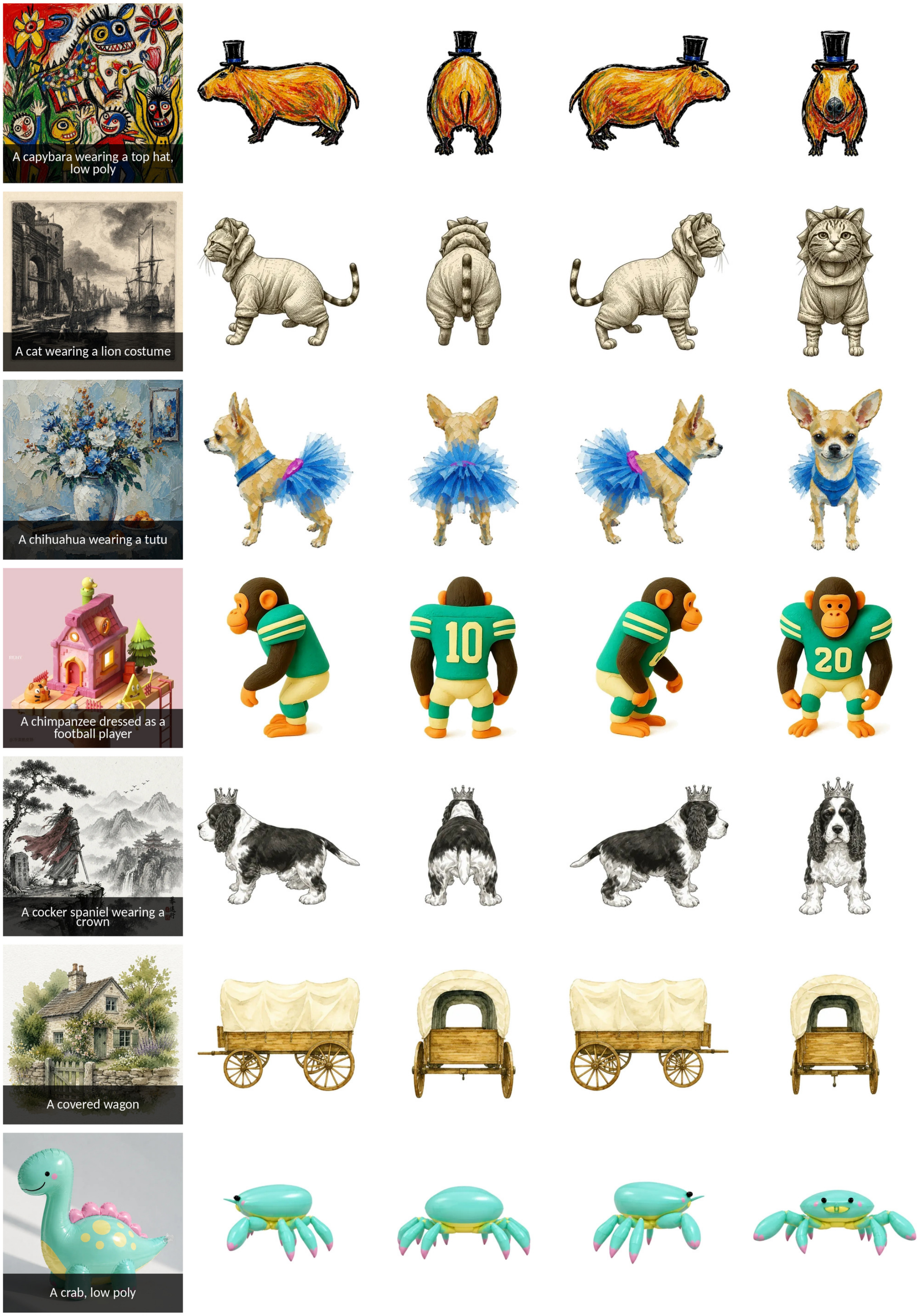


Figure 14: Additional text-guided StyleMV results (5/9). Each row presents the style reference with its text prompt and the generated multi-view result as separate view panels.

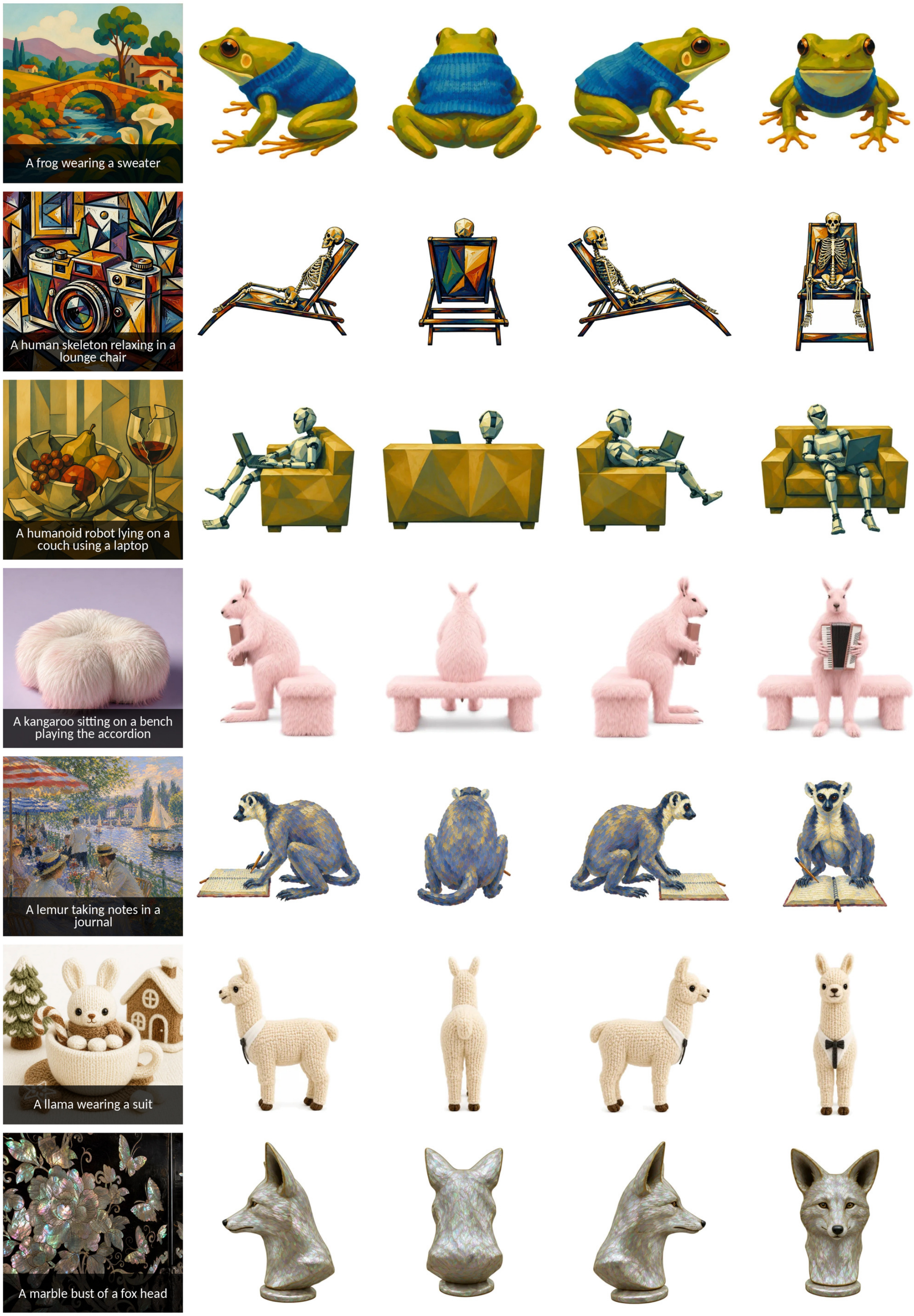


Figure 15: Additional text-guided StyleMV results (6/9). Each row presents the style reference with its text prompt and the generated multi-view result as separate view panels.

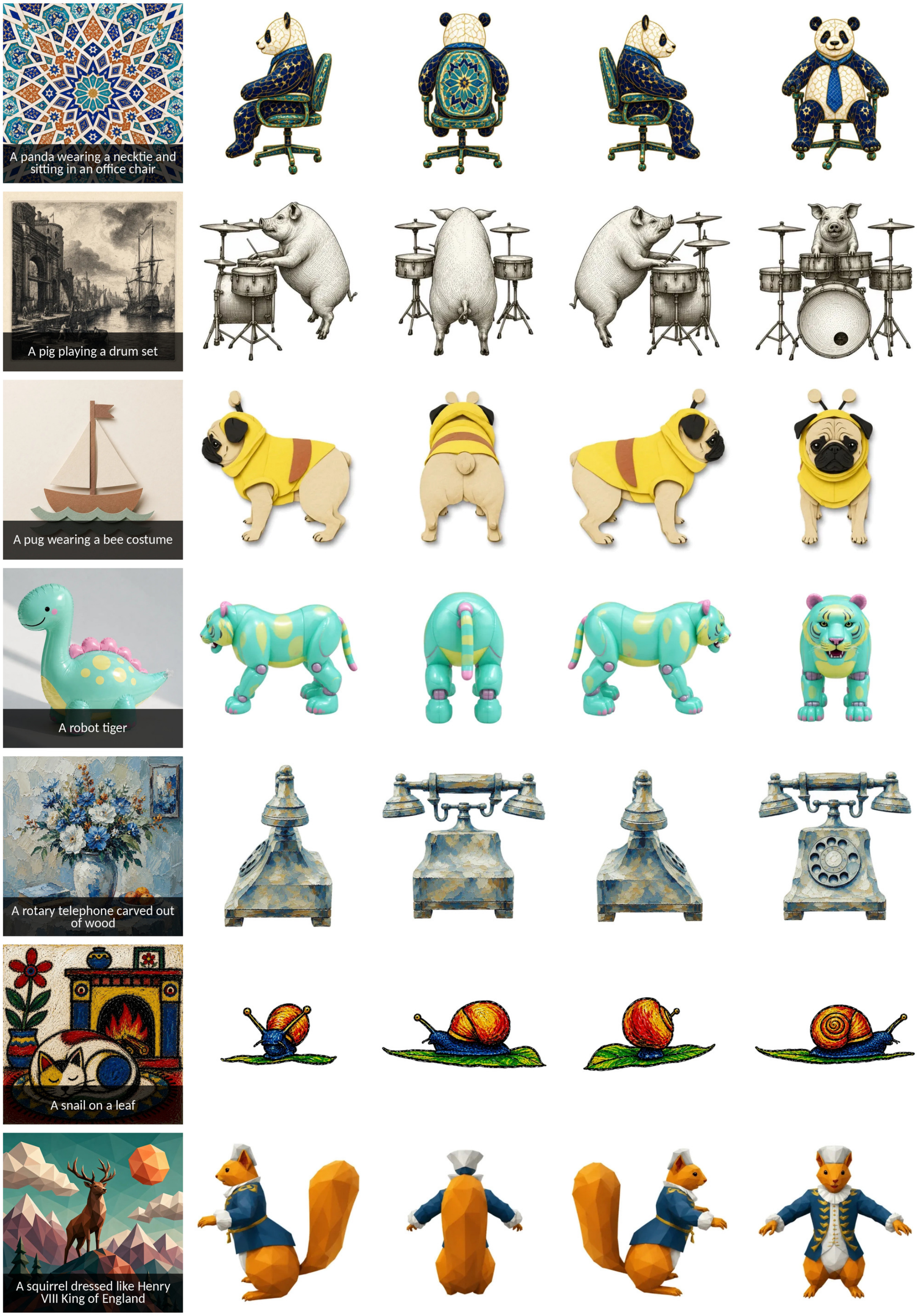


Figure 16: Additional text-guided StyleMV results (7/9). Each row presents the style reference with its text prompt and the generated multi-view result as separate view panels.

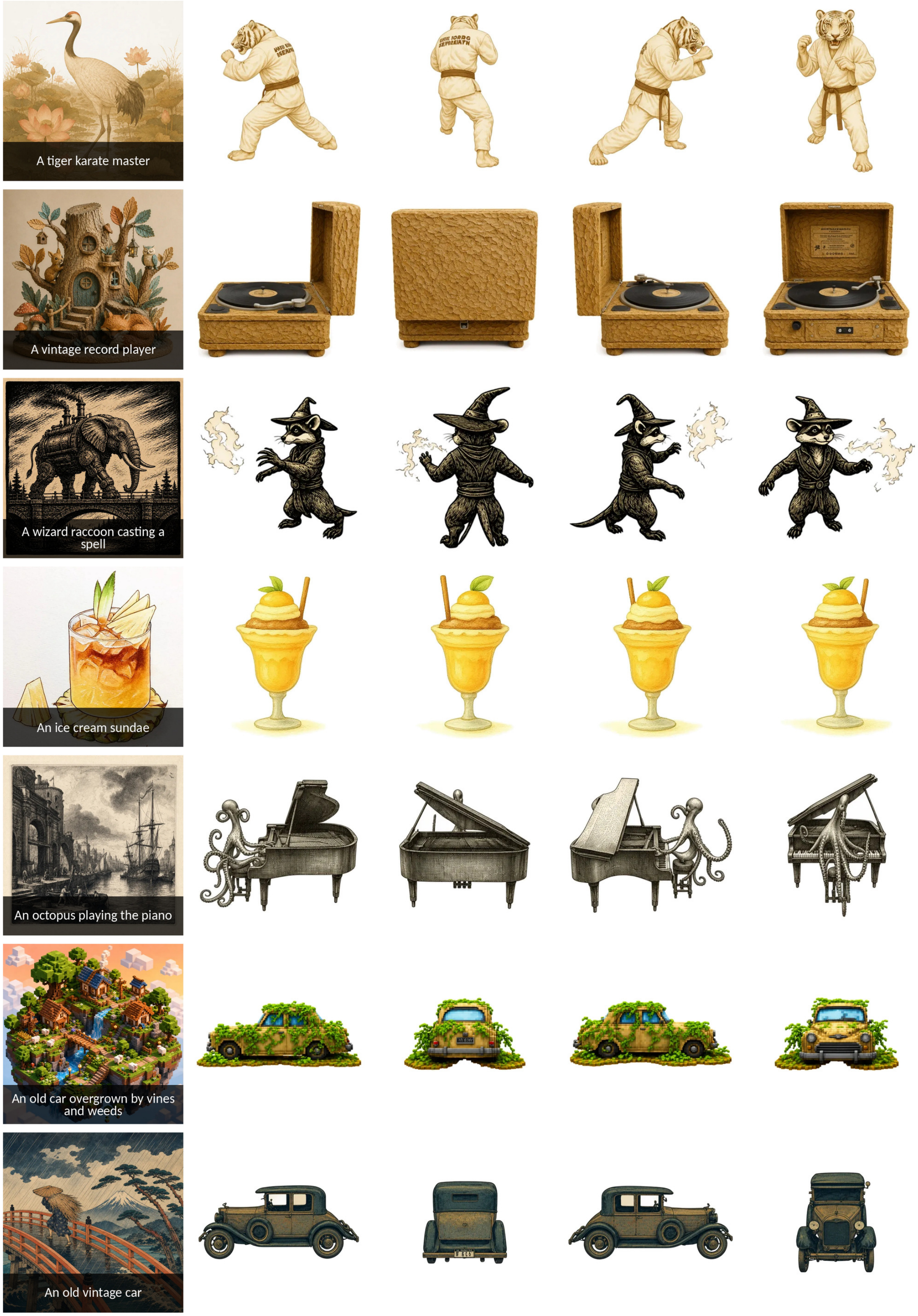


Figure 17: Additional text-guided StyleMV results (8/9). Each row presents the style reference with its text prompt and the generated multi-view result as separate view panels.

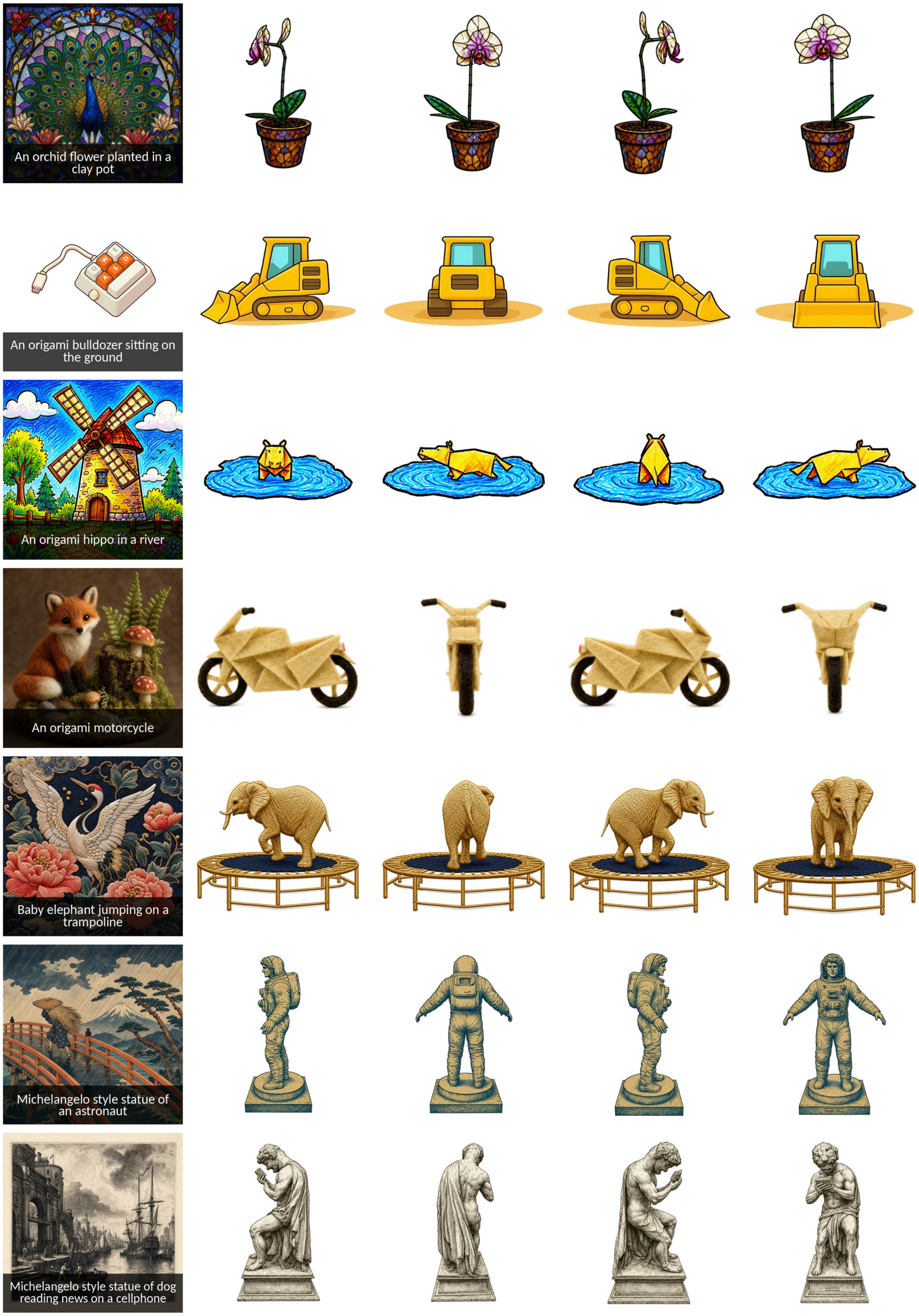


Figure 18: Additional text-guided StyleMV results (9/9). Each row presents the style reference with its text prompt and the generated multi-view result as separate view panels.


\end{document}